\documentclass{article}

\usepackage{style/iclr2027_conference,times}
\iclrfinalcopy
\usepackage[T1]{fontenc}
\usepackage[nopatch=footnote]{microtype}
\usepackage{amsmath,amssymb,mathtools,bm}
\usepackage{amsthm}
\usepackage{float}
\usepackage{placeins}
\usepackage{algorithm}
\usepackage{algpseudocode}
\usepackage{booktabs,tabularx,array}
\usepackage{graphicx}
\usepackage{enumitem}
\usepackage{xcolor}
\usepackage[hidelinks]{hyperref}
\usepackage{url}
\usepackage{aliascnt}
\usepackage[nameinlink,capitalise,noabbrev]{cleveref}
\crefname{section}{Section}{Sections}
\Crefname{section}{Section}{Sections}
\crefname{subsection}{Section}{Sections}
\Crefname{subsection}{Section}{Sections}
\crefname{appendix}{Appendix}{Appendices}
\Crefname{appendix}{Appendix}{Appendices}
\crefname{subappendix}{Appendix}{Appendices}
\Crefname{subappendix}{Appendix}{Appendices}

\newcommand{\R}{\mathbb R}
\newcommand{\E}{\mathbb E}
\newcommand{\F}{\mathcal F}
\newcommand{\TopSVD}{\operatorname{TopSVD}}
\newcommand{\diag}{\operatorname{diag}}
\newcommand{\frob}[1]{\left\lVert #1\right\rVert_{\mathrm F}}
\newcommand{\opnorm}[1]{\left\lVert #1\right\rVert_{2}}
\newcommand{\maxnorm}[1]{\left\lVert #1\right\rVert_{\max}}
\newcommand{\ip}[2]{\left\langle #1,#2\right\rangle}
\newcommand{\Had}{\mathbin{\circ}}

\usepackage{xcolor}
\definecolor{lightgreen}{RGB}{225,245,230}
\makeatletter
\newcommand{\highlightstate}[2]{%
    \State
    \begingroup
    \setlength{\fboxsep}{2pt}%
    \colorbox{lightgreen}{%
        \parbox{\dimexpr\linewidth-\ALG@tlm-2\fboxsep\relax}{%
            \strut #1\hfill $\triangleright$~#2%
        }%
    }%
    \endgroup
}
\makeatother

\theoremstyle{plain}
\newtheorem{theorem}{Theorem}[section]
\newaliascnt{lemma}{theorem}
\newtheorem{lemma}[lemma]{Lemma}
\aliascntresetthe{lemma}
\newaliascnt{proposition}{theorem}
\newtheorem{proposition}[proposition]{Proposition}
\aliascntresetthe{proposition}
\newaliascnt{corollary}{theorem}
\newtheorem{corollary}[corollary]{Corollary}
\aliascntresetthe{corollary}

\theoremstyle{definition}
\newaliascnt{assumption}{theorem}
\newtheorem{assumption}[assumption]{Assumption}
\aliascntresetthe{assumption}
\newaliascnt{definition}{theorem}

\aliascntresetthe{definition}
\theoremstyle{definition}
\newaliascnt{remark}{theorem}
\newtheorem{remark}[remark]{Remark}
\aliascntresetthe{remark}
\crefname{lemma}{Lemma}{Lemmas}
\Crefname{lemma}{Lemma}{Lemmas}
\crefname{proposition}{Proposition}{Propositions}
\Crefname{proposition}{Proposition}{Propositions}
\crefname{corollary}{Corollary}{Corollaries}
\Crefname{corollary}{Corollary}{Corollaries}
\crefname{assumption}{Assumption}{Assumptions}
\Crefname{assumption}{Assumption}{Assumptions}
\crefname{definition}{Definition}{Definitions}
\Crefname{definition}{Definition}{Definitions}
\crefname{remark}{Remark}{Remarks}
\Crefname{remark}{Remark}{Remarks}

\title{PreFira: Historical Prescaling for Subspace Optimization}

\author{
    \textbf{Yanzhou Wei}\footnotemark[1] \\
    University of Science and Technology of China \\
    \texttt{jacey\_wei@mail.ustc.edu.cn}
    \And
    \textbf{Yutong He}\footnotemark[1] \\
    Peking University \\
    \texttt{yutonghe@pku.edu.cn}
    \AND
    \textbf{Shengping Xie} \\
    Peking University \\
    \texttt{2300010702@stu.pku.edu.cn}
    \And
    \textbf{Boao Kong} \\
    Peking University \\
    \texttt{kongboao@stu.pku.edu.cn}
    \AND
    \textbf{Kun Yuan}\footnotemark[2] \\
    Peking University \\
    \texttt{kunyuan@pku.edu.cn}
}

\begin{document}
\maketitle
\begingroup
\renewcommand{\thefootnote}{\fnsymbol{footnote}}%
\footnotetext[1]{Equal contribution.}
\footnotetext[2]{Corresponding author.}
\setcounter{footnote}{0}%
\endgroup
\lhead{}

\begin{abstract}
Subspace methods for memory-efficient large language model training reduce
optimizer-state memory by selecting a low-rank subspace. Fira
\citep{chen2025fira}, building on GaLore \citep{zhao2024galore}, rescales the
current residual gradient to approximate a full-parameter adaptive update.
We give an explicit counterexample in which Fira does not converge due to zero scaling factor. A second counterexample shows that Fira can also diverge with arbitrarily high prescribed probability from sufficiently large initialization, because scaling factors can cause negative coupling. In light of this, we propose \textbf{PreFira}, which
uses historical \textbf{pre}scaling for \textbf{Fira}. Under standard assumption, PreFira reaches standard covergence rate under deterministic and stochastic settings. Our experiments empirically shows that PreFira achieves better performance than Fira in pretraining and finetuning tasks.
\end{abstract}

\section{Introduction}
\label{sec:introduction}

Large language models (LLMs) have demonstrated remarkable performance across a wide range of tasks, including natural language processing, reasoning, and coding. However, training increasingly large models incurs substantial memory costs, particularly from optimizer states. Adaptive optimizers such as Adam \citep{kingma2014adam} and AdamW \citep{loshchilov2019adamw} maintain first- and second-moment estimates of gradients, introducing considerable memory overhead. To address this challenge, low-rank and subspace optimization methods reduce optimizer-state memory by performing optimization in compressed representations \citep{hu2021lora,lialin2023relora,han2024sltrain,pan2024lisa,song2023sift,hao2024flora,zhao2024galore}.

Among these methods, GaLore~\citep{zhao2024galore} preserves the full model parameterization while maintaining Adam states in low-dimensional gradient subspaces. It periodically constructs a low-rank projection via singular value decomposition (SVD) of the current gradient and performs adaptive optimization within that subspace. Although this substantially reduces optimizer-state memory, it discards gradient components orthogonal to the subspace. This information loss can limit optimization performance, particularly at low projection ranks. Moreover, recent theoretical results show that GaLore can fail to converge under stochastic gradient noise \citep{he2025subspace}.

Fira~\citep{chen2025fira} addresses the discarded-gradient problem by adding a scaled residual to GaLore's projected Adam update. Let $P_t$ be an orthonormal projection basis, $G_t$ the current stochastic gradient, and $N_t$ the projected Adam direction. Focusing on the residual-scaling mechanism, the update direction of Fira, prior to applying its norm-growth limiter, takes the form
\begin{equation}
P_tN_t+(I-P_tP_t^\top)G_t\operatorname{diag}(q_t),
\label{eq:intro-fira-direction}
\end{equation}
where $(I-P_tP_t^\top)G_t$ is the gradient component orthogonal to the selected subspace, and the column-wise factors $q_t$ are ratios of projected Adam-update norms to projected gradient norms. By incorporating this scaled residual, Fira aims to recover gradient information discarded by GaLore without maintaining full-dimensional Adam states. Empirically, Fira improves upon GaLore while preserving its memory efficiency. Related methods, including APOLLO~\citep{zhu2024apollo} and SubTrack++~\citep{rajabi2026subtrack++}, also address information loss in memory-efficient optimization.

However, incorporating discarded gradient information through residual correction does not necessarily guarantee convergence. In Fira, the residual gradient is scaled by $\operatorname{diag}(q_t)$, whose column-wise scaling factors are computed from the current stochastic gradient. This introduces two distinct difficulties. First, these factors may vanish, completely suppressing nonzero residual gradients. Second, even when bounded away from zero, their dependence on the same stochastic gradient as the residual can prevent the expected correction from contributing to descent, despite conditional gradient unbiasedness. These observations highlight a gap between Fira's empirical effectiveness and its theoretical convergence properties.

In this work, we systematically investigate the convergence behavior of Fira under stochastic optimization. We identify two distinct failure mechanisms through explicit counterexamples and propose PreFira, which introduces historical prescaling to eliminate the direct dependence between residual scaling factors and the current stochastic gradient. Specifically, PreFira replaces current-sample scaling with an exponential moving average of past scaling ratios and incorporates lower clipping to prevent residual suppression. These modifications enable us to establish convergence guarantees without requiring randomized projections or increasing batch sizes. We further evaluate PreFira on language-model pre-training and fine-tuning tasks, demonstrating improvements over Fira.

\subsection{Fundamental Questions and Main Results}

\paragraph{Q1. Does Fira converge to stationary solutions under standard stochastic assumptions?}
Not in general. We establish two counterexamples revealing distinct failure mechanisms.

\emph{Zero scaling.}
We construct a smooth quadratic counterexample showing that Fira can fail to converge for any projection rank $1\le r<n$ (\cref{thm:standard-fira-nonconvergence}). The failure arises because the projected gradient can vanish in certain columns even when the corresponding residual gradients are nonzero, causing the scaling factors to become zero and suppressing the residual updates. Imposing a positive lower bound on the scaling factors eliminates this particular obstruction.

\emph{Same-sample dependence.}
We construct a second counterexample showing that Fira can fail to converge under stochastic optimization (\cref{thm:true-feedback-nonconvergence}). The failure arises from the dependence between the scaling factors and the current stochastic gradient, which can cause the residual correction to oppose descent.

\paragraph{Q2. How can Fira be modified to achieve provable convergence?}
Motivated by the two counterexamples, we propose PreFira, which combines lower clipping and historical prescaling to address zero scaling and same-sample dependence, respectively. Specifically, PreFira replaces current-sample scaling with a normalized exponential moving average (EMA) of past scaling ratios, so that the residual scaling factors are determined before observing the current stochastic gradient. PreFira also transports the first-moment estimate when the projection basis is updated (\cref{sec:method}). Under standard assumptions, we establish the following convergence bound for PreFira with stepsize $0<\eta\le c/L$ and projection-update interval $\tau\ge 1/(L\eta)$ (\cref{thm:prefira-theory-master})
\begin{equation}
\frac{1}{T}\sum_{t=0}^{T-1}
\mathbb{E}\left[\|\nabla f(W_t)\|_F^2\right]
\le
\mathcal{O}\!\left(
\frac{\Delta_0}{\eta T}
+L\eta\sigma^2
\right),
\label{eq:intro-master-rate}
\end{equation}
where $\Delta_0=f(W_0)-f_\star$, $L$ is the smoothness constant, $\sigma^2$ is the variance bound, and $c>0$ is a constant. In the stochastic setting, for $\Delta_0>0$, choosing the stepsize $\eta=(L/c+\sigma\sqrt{LT/\Delta_0})^{-1}$ and the projection-update interval $\tau=\lceil 1/(L\eta)\rceil$ yields an $\mathcal{O}(\sqrt{L\Delta_0\sigma^2/T}+L\Delta_0/T)$ convergence rate in terms of the average expected squared gradient norm (\cref{cor:sqrt-rate}). In the deterministic setting, a constant stepsize $\eta=c/L$ and a constant projection-update interval $\tau=\lceil 1/c\rceil$ yield an $\mathcal{O}(L\Delta_0/T)$ convergence rate (\cref{rem:deterministic-rate}). Importantly, our convergence analysis allows arbitrary orthonormal projection bases, including those computed via SVD of the current stochastic gradient, without requiring randomized projections or increasing batch sizes (\cref{rem:any-projector-error-feedback}).

\subsection{Contributions}

Our main contributions are:
\begin{itemize}[leftmargin=1.2em,itemsep=0.25em,topsep=0.3em]

\item \textbf{Non-convergence of Fira.}
We establish two counterexamples showing that zero scaling can prevent convergence and that same-sample dependence can cause high-probability divergence (\cref{thm:standard-fira-nonconvergence,thm:true-feedback-nonconvergence}).

\item \textbf{PreFira.}
We propose PreFira, which combines historical prescaling and lower clipping while preserving memory efficiency. Experiments demonstrate improvements over Fira in LLaMA pre-training and RoBERTa-base fine-tuning (\cref{tab:llama-ranks,tab:roberta-glue}).

\item \textbf{Convergence guarantees.}
We establish $O(T^{-1/2})$ stochastic and $O(T^{-1})$ deterministic convergence rates for PreFira in terms of the average expected squared gradient norm. Our analysis accommodates arbitrary orthonormal projection bases, including those computed from the current stochastic gradient (\cref{thm:prefira-theory-master,cor:sqrt-rate,rem:deterministic-rate,rem:any-projector-error-feedback}).

\end{itemize}

\subsection{Related Work}

\paragraph{Memory-efficient training.}
The substantial optimizer-state memory required by adaptive optimizers has motivated various memory-efficient training methods. LoRA~\citep{hu2021lora} and ReLoRA~\citep{lialin2023relora} reduce memory through low-rank adapters and periodic merging, while SIFT~\citep{song2023sift}, SLTrain~\citep{han2024sltrain}, and LISA~\citep{pan2024lisa} employ sparse or selective training strategies. These approaches primarily reduce memory by restricting trainable parameters or update structures. In contrast, subspace optimization methods preserve the full parameterization while maintaining optimizer states in compressed representations. GaLore~\citep{zhao2024galore} employs periodically updated low-rank gradient subspaces, and GaLore 2~\citep{su2025galore2} extends this approach to larger-scale pre-training. FLORA~\citep{hao2024flora} and GoLore~\citep{he2025subspace} explore changing stochastic projections, while Fira~\citep{chen2025fira} incorporates scaled residual gradients to recover information discarded by projection. SubTrack++~\citep{rajabi2026subtrack++} further investigates gradient subspace tracking and information recovery. Other approaches include APOLLO~\citep{zhu2024apollo}, which approximates adaptive scaling through low-rank projections, and Adam-mini~\citep{zhang2025adam}, which reduces optimizer memory through block-wise learning rates.

\paragraph{Error feedback and residual correction.} 
Error feedback was originally developed to compensate for gradient compression errors in communication-efficient distributed optimization~\citep{seide2014onebit,karimireddy2019errorfeedback}. By accumulating and reinjecting discarded gradient information, it improves the convergence of compressed optimization methods~\citep{gorbunov2021faster,vogels2019powersgd}. However, classical error feedback requires a persistent full-dimensional residual buffer, which can undermine memory efficiency. LDAdam~\citep{robert2025ldadam} extends error feedback to low-dimensional adaptive optimization but still relies on a full-dimensional error-feedback state. Although LDAdam avoids additional memory allocation by storing its full-dimensional error-feedback state in the gradient storage, this design prevents per-layer parameter updates and gradient clipping. In contrast, Fira~\citep{chen2025fira} construct residual corrections directly from the current gradient without maintaining a persistent full-dimensional error buffer. PreFira further uses historical scaling factors to control the residual correction while retaining compressed optimizer states.

\paragraph{Convergence of low-rank and subspace optimization.} \citet{he2025subspace} show that GaLore can fail to converge in the presence of stochastic gradient noise and identify conditions under which convergence can be recovered through sufficiently large batches, isotropic noise, or randomized projections. Related work provides theoretical results for RAC-LoRA~\citep{malinovsky2024rac} and LOZO~\citep{chen2025lozo} and analyzes the optimization landscapes of LoRA and GaLore~\citep{liu2025optimization}. LDAdam~\citep{robert2025ldadam} establishes convergence guarantees for low-dimensional adaptive optimization with full-dimensional error feedback. In concurrent work, \citet{yang2026memory} establish convergence guarantees for subspace momentum SGD and Muon with residual correction.

\section{Preliminaries and Assumptions}
\label{sec:preliminaries}

\paragraph{Notation.}
For matrices $U,V$ of the same shape, define the Frobenius inner product
$\ip{U}{V}=\operatorname{tr}(U^\top V)$, the Frobenius norm
$\frob{U}=\sqrt{\ip{U}{U}}$, and the maximum-entry norm
$\maxnorm{U}=\max_{i,j}|U_{ij}|$.
The notation $\|\cdot\|_2$ denotes the Euclidean norm for vectors and the spectral norm for matrices.
The operators $\Had$, $\oslash$, $(\cdot)^{\circ 2}$, and $(\cdot)^{\circ -1}$
denote elementwise multiplication, division, squaring, and reciprocation, respectively.
Square roots and maxima of arrays are also taken elementwise, and scalar addition to an array is understood elementwise.
For $U\in\R^{m\times n}$ and $1\le r\le\min\{m,n\}$,
$\TopSVD_r(U)\in\R^{m\times r}$ denotes a matrix whose columns are orthonormal left singular vectors corresponding to the $r$ largest singular values of $U$. For $U \in \R^{m \times n},$ $U_{:,j}$ implies the $j^{th}$ column of $U$.

\subsection{Full-parameter training}
Let $f:\R^{m\times n}\to\R$ denote the training objective, and let $W_t\in\R^{m\times n}$ be the parameter matrix at iteration $t$, initialized at a deterministic point $W_0$. Let $\F_t^-$ denote the sigma-field generated by the optimization history before sampling at iteration $t$, so that $g_t=\nabla f(W_t)$ is $\F_t^-$-measurable. A stochastic gradient $\widehat G_t$ is conditionally unbiased if
$\E[\widehat G_t\mid\F_t^-]=g_t$. Full-parameter Adam maintains first- and second-moment estimates of the same dimensions as $W_t$, initialized at $M_{-1}^{\rm full}=V_{-1}^{\rm full}=0$:
\begin{equation}
\begin{aligned}
M_t^{\rm full}
=\beta_1M_{t-1}^{\rm full}
 +(1-\beta_1)\widehat G_t,\quad \quad 
V_t^{\rm full}
=\beta_2V_{t-1}^{\rm full}
 +(1-\beta_2)\widehat G_t^{\circ2}.
\end{aligned}
\end{equation}

Following the original Fira implementation~\citep{chen2025fira}, we use the bias-correction factor
$c_t=(1-\beta_2^{t+1})^{1/2}/(1-\beta_1^{t+1})$
and place the numerical stabilizer $\varepsilon$ outside the square root of the uncorrected second-moment estimate. To stabilize the adaptive preconditioner, we adopt the AMSGrad-type elementwise maximum~\citep{reddi2018convergence} 
$
\widetilde V_t^{\rm full}
=\max\bigl\{\widetilde V_{t-1}^{\rm full},
V_t^{\rm full}\bigr\}
$
where 
$\widetilde V_{-1}^{\rm full}=0$.
The resulting full-parameter training update is
\begin{equation}
W_{t+1}
=W_t-\eta_t c_t M_t^{\rm full}
\oslash\bigl(\sqrt{\widetilde V_t^{\rm full}}+\varepsilon\bigr).
\end{equation}

\subsection{Fira: Projected Adam with Residual Correction}

Fira~\citep{chen2025fira} extends GaLore~\citep{zhao2024galore} by incorporating gradient information discarded by low-rank projection. Let $G_t\in\R^{m\times n}$ denote the stochastic gradient and $P_t\in\R^{m\times r}$ an orthonormal projection basis. Fira periodically updates $P_t=\TopSVD_r(G_t)$ and reuses the previous basis between updates. The projected gradient and its orthogonal residual are defined as
\begin{equation}
R_t=P_t^\top G_t,\qquad
E_t=(I-P_tP_t^\top)G_t.
\label{eq:basic-channels}
\end{equation}
Fira maintains low-dimensional Adam states $M_t,V_t\in\R^{r\times n}$, initialized at $M_{-1}=V_{-1}=0$: 
\begin{equation}
 M_t=\beta_1M_{t-1}+(1-\beta_1)R_t,\quad
 V_t=\beta_2V_{t-1}+(1-\beta_2)R_t^{\circ2},\quad
 N_t={c_t}M_t\oslash(\sqrt{\widetilde{V}_t}+\varepsilon),
 \label{eq:no-transport-direction}
\end{equation}
where $\widetilde V_t=\max\bigl\{\widetilde V_{t-1},V_t\bigr\}$ with $\widetilde V_{-1}=0$. Unlike GaLore, which restricts updates to the projected subspace, Fira incorporates the orthogonal residual through column-wise norm-based scaling:
\begin{equation}
q_{t,j}=
\frac{\opnorm{N_{t,:,j}}}
{\opnorm{R_{t,:,j}}+\varepsilon}.
\label{eq:fresh-ratio}
\end{equation}
The resulting update direction and parameter update are given by
\begin{equation}
D_t=P_tN_t+E_t\diag(q_t),
\qquad
W_{t+1}=W_t-\eta_t D_t,
\label{eq:fira-direction}
\end{equation}
This formulation highlights how Fira incorporates gradient information outside the selected subspace while maintaining low-dimensional optimizer states. For improved empirical stability, the original Fira implementation~\citep{chen2025fira} additionally employs a norm-growth limiter on the residual update and follows Adam's second-moment update without the nondecreasing maximum.

\subsection{Assumptions for Smooth Nonconvex Optimization}
\label{sec:standing-assumptions}

We impose the following assumptions used throughout the paper.

\begin{assumption}
\label{ass:objective}
The objective $f$ is $L$-smooth and bounded below by $f_\star$. Define the initial optimality gap as
$\Delta_0=f(W_0)-f_\star$.
\end{assumption}

\begin{assumption}
\label{ass:oracle}
The stochastic gradient $\widehat G_t$ is conditionally unbiased, with bounded conditional variance and almost-surely bounded norm:
\begin{equation}
 \E[\widehat G_t\mid\F_t^-]=\nabla f(W_t),
 \quad
 \E\!\left[\frob{\widehat G_t-\nabla f(W_t)}^2\mid\F_t^-\right]\le\sigma^2,
 \quad
 \frob{\widehat G_t}\le G\ \text{almost surely}.
 \label{eq:oracle-assumption}
\end{equation}
\end{assumption}

Conditional unbiasedness and bounded variance are standard assumptions in stochastic nonconvex optimization, while the almost-sure gradient norm bound is commonly used in convergence analyses of Adam-type methods~\citep{reddi2018convergence}.

\section{Non-convergence of Fira}
\label{sec:counterexample}

Fira uses residual correction to recover gradient information discarded by low-rank projection. Its effectiveness, however, depends critically on how the residual is scaled. We identify two failure mechanisms of Fira under \cref{ass:objective,ass:oracle}. First, the scaling factor can vanish even when the residual contains the entire true gradient, completely suppressing descent. A natural remedy is to impose a positive lower bound on the scaling factors. Yet our second counterexample reveals a subtler issue: even strictly positive scaling factors can reverse the expected descent direction and cause divergence through their dependence on the current stochastic gradient.

\begin{figure}[t]
	\centering
\includegraphics[width=\linewidth]{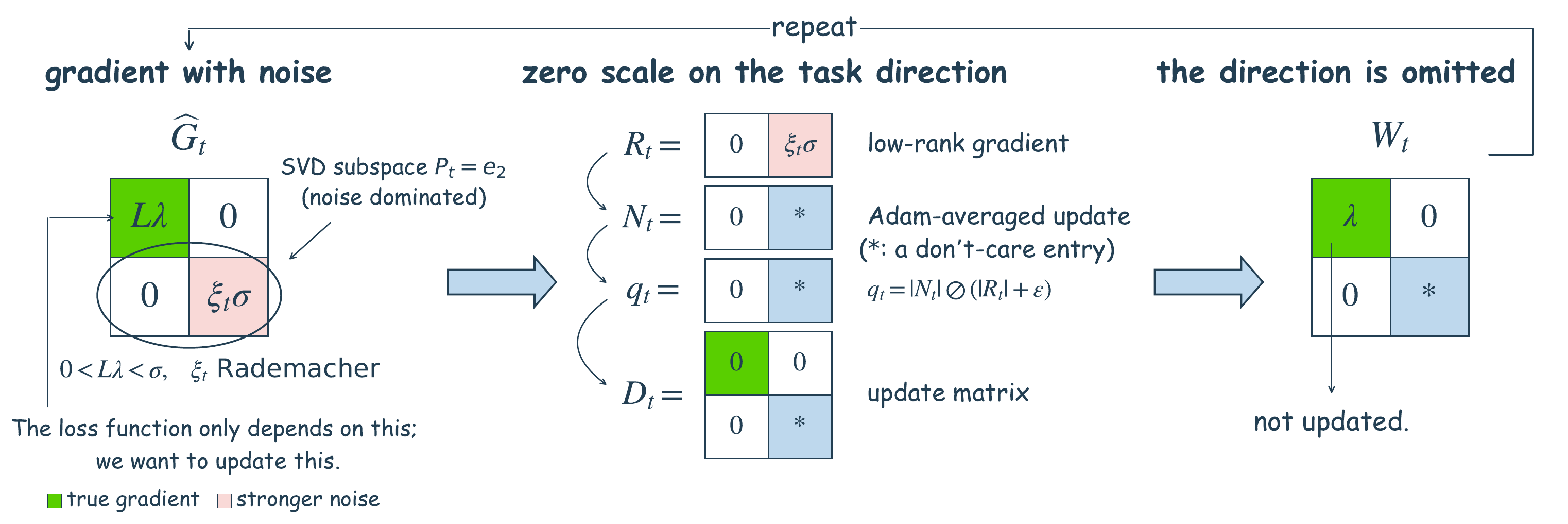}
	\caption{\small \textbf{Failure due to zero scale.} The projection captures only noise, while zero scaling suppresses the entire true gradient retained in the residual.}
	\label{fig:zero_scale}
\end{figure}

\subsection{Non-convergence due to Zero Scaling}

We construct a smooth quadratic counterexample in which Fira's scaling rule suppresses the entire true gradient despite its full retention in the residual. Consider
\begin{equation}
f(W)=\frac{L}{2}\|e_1^\top W\|_2^2,\qquad
\widehat G_t=\nabla f(W_t)+\xi_t\widetilde\sigma D,\qquad
W_0=\lambda e_1e_1^\top,
\label{eq:concrete-counterexample}
\end{equation}
where $e_1=(1,0,\ldots,0)^\top\in\R^n$, $L,\sigma>0$, $D=\diag(0,1,\sqrt{2},\ldots,\sqrt{n-1})$, and $\{\xi_t\}$ are i.i.d.\ Rademacher random variables independent of the past.
Set $\widetilde\sigma=\sigma/\sqrt{n(n-1)/2}$ and $0<\lambda<\widetilde\sigma/L$.
The stochastic gradient is conditionally unbiased with variance $\sigma^2$. Suppose $e_1^\top W_t=\lambda e_1^\top$, as at initialization. Then
\begin{equation}
\widehat G_t=\diag\bigl(
L\lambda,\xi_t\widetilde\sigma,
\xi_t\sqrt{2}\widetilde\sigma,\ldots,
\xi_t\sqrt{n-1}\widetilde\sigma\bigr).
\end{equation}
Since $L\lambda<\widetilde\sigma$, all noise singular values dominate the signal, making the top-$r$ left singular subspace orthogonal to $e_1$ for any $1\le r<n$.
Consequently, $R_{t,:,1}=0$ and, by zero momentum initialization, $M_{t,:,1}=N_{t,:,1}=0$.
Thus, $q_{t,1}=0$ despite $E_{t,:,1}=L\lambda e_1\neq0$, completely suppressing the true gradient in \cref{eq:fira-direction}. It follows that $e_1^\top W_{t+1}=e_1^\top W_t=\lambda e_1^\top$, leaving the first row of $W_t$ unchanged throughout the optimization. Figure~\ref{fig:zero_scale} illustrates this mechanism.

\begin{theorem}[Non-convergence due to zero scaling]
\label{thm:standard-fira-nonconvergence}
For every $n\ge2$ and $1\le r<n$, there exist a smooth objective satisfying \cref{ass:objective}, a stochastic oracle satisfying \cref{ass:oracle}, and a deterministic initialization such that original Fira fails to converge to a stationary point. In particular, the construction in \cref{eq:concrete-counterexample} satisfies
\begin{equation}
\|\nabla f(W_t)\|_F=L\lambda>0,
\qquad \forall t\ge0,
\end{equation}
almost surely, for any constant stepsize $\eta>0$, projection-update interval $\tau\in\mathbb N_+$, Adam decay parameters $(\beta_1,\beta_2)\in[0,1)^2$, stabilizer $\varepsilon>0$.
\end{theorem}

The proof is provided in Appendix~\ref{app:standard-fira-counterexample-proof}. Unlike purely projection-based methods such as GaLore, Fira explicitly retains the entire true gradient in its residual. Nevertheless, its norm-based scaling completely suppresses this information. A natural remedy is to impose a positive lower bound on the scaling factors, e.g., $q_{t,j}\leftarrow\max\{\alpha,q_{t,j}\}$ for some $\alpha>0$. This eliminates the zero-scaling obstruction in the above construction. \emph{But is positive scaling alone sufficient to guarantee convergence?} Our next counterexample shows that the answer is negative.

\begin{figure}[t]
    \centering
    \includegraphics[width=\linewidth]
    {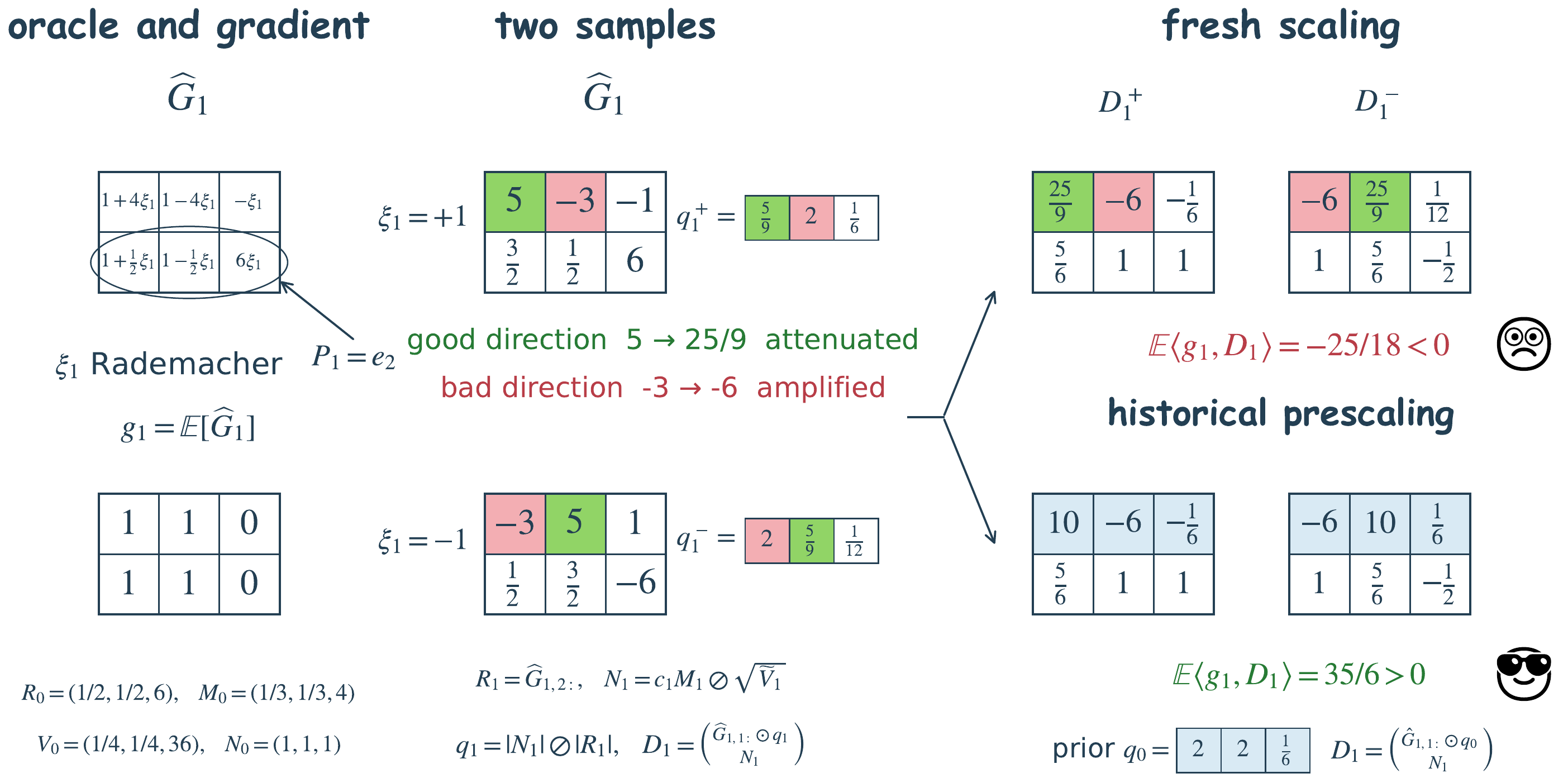}
    \caption{\small \textbf{Same-sample coupling in Fira.}
    Fresh scaling attenuates favorable residuals and amplifies
    unfavorable ones, reversing the expected alignment ($-25/18$).
    In contrast, historical prescaling using $q_0$ preserves
    positive alignment ($35/6$).
    We set $\beta_1=1/3$, $\beta_2=\varepsilon=0$, and
    $R_0=(1/2,1/2,6)$.
    The oracle differs from that used in
    \cref{thm:true-feedback-nonconvergence}.}
    \label{fig:same_sample_couple}
\end{figure}

\subsection{Non-convergence due to same-sample coupling}
\label{sec:same-sample-coupling}

Even strictly positive scaling factors can reverse the expected descent direction when they depend on the current stochastic gradient. For example, let a scalar stochastic gradient $g$ take values $3$ and $-1$ with equal probability, and let the corresponding scaling factors $q$ be $1$ and $4$, respectively.
Although $\E[g]=1$ and $q\ge1$, we have $\E[qg]=(3-4)/2=-1/2<0$.
This raises a natural question: \emph{Can such adverse dependence arise from Fira's specific norm-based scaling rule?}

To see how this phenomenon arises in Fira, recall that both the scaling factor $q_{t,j}$ and the residual $E_{t,:,j}$ are computed from the same stochastic gradient $G_t$.
Let $\E_t[\cdot]=\E[\cdot\mid\F_t^-]$ and define $a_{t,j}=\langle\nabla f(W_t)_{:,j},E_{t,:,j}\rangle$ as the alignment between the residual and the true gradient in column $j$.
The expected alignment after scaling admits the decomposition
\begin{equation}
\underbrace{\E_t[q_{t,j}a_{t,j}]}_{\text{Scaled alignment}}
=
\underbrace{\E_t[q_{t,j}]\E_t[a_{t,j}]}_{\text{Product of conditional means}}
+
\underbrace{\operatorname{Cov}_t(q_{t,j},a_{t,j})}_{\text{Same-sample coupling}}.
\label{eq:same-sample-coupling}
\end{equation}
Even when $q_{t,j}>0$ and $\E_t[a_{t,j}]>0$, a sufficiently negative covariance can reverse the expected alignment.
Intuitively, Fira may assign larger scaling factors to residuals opposing the true gradient and smaller ones to those aligned with it, thereby favoring ascent over descent.

Figure~\ref{fig:same_sample_couple} illustrates this mechanism using Fira's norm-based scaling rule. In the first two columns, fresh scaling attenuates the favorable residual from $5$ to $25/9$ while amplifying the unfavorable one from $-3$ to $-6$. Consequently, even after accounting for the projected update, the expected alignment of the full update becomes negative, yielding $\E[\langle g_1,D_1\rangle]=-25/18$. Our next result establishes a stronger consequence. Such adverse coupling can persist throughout optimization and cause Fira to diverge with arbitrarily high probability, even on a smooth convex objective.

\begin{theorem}[Non-convergence due to same-sample coupling]
\label{thm:true-feedback-nonconvergence}
For any $(\beta_1,\beta_2)\in[0,1)^2$ and
$0<\varepsilon\le10^{-3}$, there exists a smooth convex
problem instance satisfying \cref{ass:objective,ass:oracle}, with scaling factors in the four task-bearing columns strictly positive every step,
on which rank-one Fira diverges with arbitrarily high probability. Specifically, for any constant stepsize $\eta>0$ and $p\in(0,1)$, there exists a deterministic initialization such that, with probability at least $p$,
\begin{equation}
    f(W_t)>1+\frac{\eta t}{2},\qquad\|\nabla f(W_t)\|_F^2=8,\qquad \forall\,t\ge0,\label{eq:feedback-main-conclusion}
\end{equation}
simultaneously for all refresh periods $\tau\in\mathbb N_+$.
\end{theorem}

The key idea behind \cref{thm:true-feedback-nonconvergence} is to construct a smooth convex objective $f(W)=\varphi(\langle C,W\rangle)$ with $C\in\R^{2\times5}$ that reduces the optimization dynamics to a scalar process $z_t=\langle C,W_t\rangle$. In the linear region of the objective, the true gradient remains constant. Although the scaling factors on all task-relevant columns remain strictly positive almost surely, their dependence on the current stochastic gradient causes Fira to systematically amplify unfavorable residuals. The resulting bias outweighs the projected update in the long run, inducing an upward drift in the objective.

By controlling the accumulated fluctuations, we show that the iterates remain in this linear region with arbitrarily high probability from sufficiently large initializations. In particular, with zero initial moments, \cref{eq:feedback-main-conclusion} holds on the same event simultaneously for all $W_0=z_0C/\|C\|_F^2$ with $z_0\ge z_p$, where $z_p>1$ is a finite threshold depending on $\eta$ and $p$. The complete construction and proof are provided in Appendix~\ref{app:counterexample-proof}.


\begin{figure}[t]
	\centering
  \includegraphics[width=0.9\linewidth]{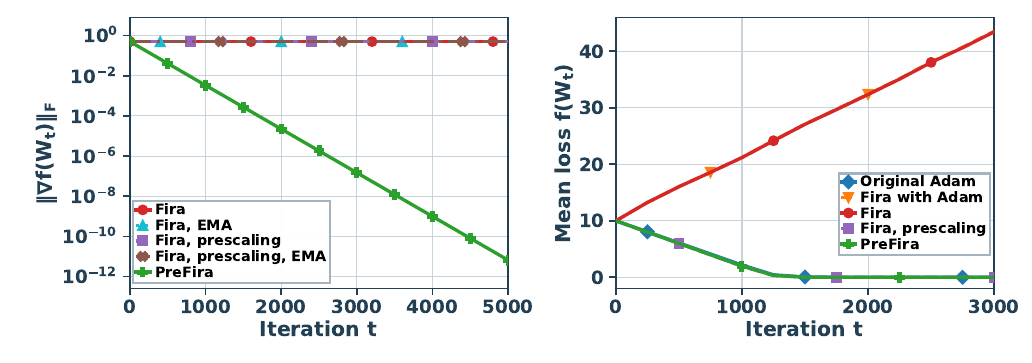}
\caption{\small \textbf{Numerical illustration of Fira's two failure mechanisms.}
\emph{Left: Zero scaling.}
Historical prescaling and exponential moving averaging (EMA) cannot prevent stagnation.
\emph{Right: Same-sample coupling.}
Fira fails to prevent divergence, whereas historical prescaling restores convergence.
The right panel reports mean loss over 64 random seeds with shared noise across methods. PreFira and Fira + prescaling are slightly faster than Adam.
Experimental details are provided in Appendix~\ref{app:adverse-alignment-experimental-setup}.}
\label{fig:loss-for-constructed-examples}
\end{figure}

\begin{remark}[Effect of the norm-growth limiter]
\label{rem:true-feedback-limiter}
Both failure mechanisms persist under Fira's original norm-growth limiter for any fixed threshold $\gamma>1$.
The limiter cannot restore a residual update suppressed by zero scaling, so \cref{thm:standard-fira-nonconvergence} remains unchanged.
For \cref{thm:true-feedback-nonconvergence}, we augment the stochastic oracle with task-independent columns that keep the limiter inactive while preserving the original scalar dynamics.
Consequently, the same divergence guarantees hold.
Appendix~\ref{app:active-limiter-embedding} provides the detailed construction and proof.
\end{remark}

Figure~\ref{fig:loss-for-constructed-examples} illustrates the two failure mechanisms.
In the first counterexample (left), historical prescaling and EMA fail to prevent stagnation, whereas lower clipping restores the suppressed residual update.
In the second (right), Fira fails to prevent divergence, whereas historical prescaling enables convergence to the minimum.

\section{PreFira: A Provably Convergent Variant of Fira}
\label{sec:method}

The two counterexamples in \cref{sec:counterexample} reveal complementary limitations of Fira's residual scaling: vanishing scaling factors and adverse same-sample coupling.
Motivated by these findings, we propose \textbf{PreFira}, a memory-efficient optimizer that combines historical prescaling and lower clipping to address these two failure mechanisms.
We further incorporate momentum transport to maintain consistency across projection-basis updates.

\subsection{Algorithm Design}
\label{sec:algorithm-design}

\textbf{Historical prescaling.}
Recall from \cref{eq:same-sample-coupling} that computing the scaling factor and residual from the same stochastic gradient introduces a potentially adverse covariance term.
To eliminate this coupling, PreFira determines the scaling factors before observing the current stochastic gradient. The simplest approach is to reuse the scaling ratios from the previous iteration, i.e., $b_t=q_{t-1}$.
Since $b_t$ is $\F_t^-$-measurable, we have
$
\E_t[b_{t,j}a_{t,j}]
=b_{t,j}\E_t[a_{t,j}],
$
which eliminates the covariance term and preserves the sign of the expected residual alignment whenever $b_{t,j}>0$. More generally, to smooth fluctuations in the scaling ratios while retaining adaptivity, PreFira maintains a bias-corrected exponential moving average (EMA) of past ratios:
\begin{equation}
h_t=\rho h_{t-1}+(1-\rho)q_t,
\qquad
b_t=\frac{h_{t-1}}{1-\rho^t},
\label{eq:prefira-ema}
\end{equation}
where $h_{-1}=\bm{0}$, $\rho\in[0,1)$, and the two updates apply for $t\ge0$ and $t\ge1$, respectively.
Setting $\rho=0$ recovers one-step delayed scaling.

\textbf{Lower clipping.}
Historical prescaling alone cannot prevent stagnation when all past scaling ratios vanish, as demonstrated by \cref{thm:standard-fira-nonconvergence}.
To address this issue, PreFira imposes an elementwise positive lower bound on the historical scaling factors:
\begin{equation}
k_{t,j}=\max\{\alpha,b_{t,j}\},
\qquad K_t=\diag(k_t),
\label{eq:prefira-clip}
\end{equation}
where $\alpha>0$. The benefit of combining historical prescaling with lower clipping can be seen from the expected residual alignment.
Between projection updates, both $P_t$ and $K_t$ are $\F_t^-$-measurable.
Recalling that $g_t=\nabla f(W_t)$, conditional unbiasedness yields
\begin{equation}
\begin{aligned}
\E_t\langle g_t,E_tK_t\rangle
&=\sum_{j=1}^n k_{t,j}
\|(I-P_tP_t^\top)g_{t,:,j}\|_2^2 \ge \alpha\|(I-P_tP_t^\top)g_t\|_F^2.
\end{aligned}
\label{eq:residual-alignment}
\end{equation}
Thus, the scaled residual guarantees positive expected alignment whenever the true gradient has a nonzero component outside the projected subspace.
At projection refresh steps, however, $P_t$ may depend on the current stochastic gradient, requiring separate treatment in our convergence analysis.

\textbf{Momentum transport.}
When the projection basis changes, the previous momentum $M_{t-1}$ and the current projected gradient $R_t$ are represented with respect to different bases.
Directly combining them, as in Fira, can introduce misalignment.
Following LDAdam~\citep{robert2025ldadam}, PreFira transports the previous momentum to the new subspace at each projection refresh:
\begin{equation}
\bar M_{t-1}=P_t^\top P_{t-1}M_{t-1},
\label{eq:prefira-transport}
\end{equation}
and sets $\bar M_{t-1}=M_{t-1}$ between refreshes.
It follows that 
$M_t=\beta_1\bar M_{t-1}+(1-\beta_1)R_t$.

\textbf{Algorithm update.} Algorithm~\ref{alg:prefira} summarizes the complete procedure of PreFira.
Unlike Fira, which computes and applies the scaling ratios within the same iteration, PreFira uses historical ratios to scale the current residual and reserves the current ratios for future updates.
This modification requires only an additional $O(n)$-dimensional state for each $m\times n$ parameter matrix, preserving the asymptotic optimizer-state memory complexity of Fira.

\begin{algorithm}[t]
\caption{PreFira. \normalfont Key modifications to Fira are highlighted in green.}
\label{alg:prefira}
\begin{algorithmic}[1]
\Require Initial point $W_0$, stepsize $\eta$, rank $r$, refresh interval $\tau$,
decay rates $\beta_1,\beta_2,\rho$, lower bound $\alpha$, and stabilizer $\varepsilon$
\State \textbf{Initialize:}
$M_{-1}=V_{-1}=\widetilde V_{-1}=0,\ h_{-1}=\bm{0},\ b_0=$ scaling factor at $t=0$.
\For{$t=0,\ldots,T-1$}
    \highlightstate{$b_t=h_{t-1}/(1-\rho^t)$ if $t\ge1$}
    {Historical prescaling}

    \highlightstate{$K_t=\diag(\max\{\alpha,b_t\})$}
    {Lower clipping}

    \State Sample $G_t$ and refresh $P_t=\TopSVD_r(G_t)$ every $\tau$ steps
    \State $R_t=P_t^\top G_t,\quad E_t=G_t-P_tR_t$

    \highlightstate{$\bar M_{t-1}=P_t^\top P_{t-1}M_{t-1}$ if $t>0$, else $0$}
    {Momentum transport}

    \State Compute $M_t,V_t,\widetilde V_t,N_t$ via
    \eqref{eq:no-transport-direction} with $M_{t-1}$ replaced by $\bar M_{t-1}$
    \State $W_{t+1}=W_t-\eta(P_tN_t+E_tK_t)$
    
    \highlightstate{Compute $q_t$ via \eqref{eq:fresh-ratio}
    and update $h_t=\rho h_{t-1}+(1-\rho)q_t$}
    {EMA}
\EndFor
\end{algorithmic}
\end{algorithm}

\newpage

\subsection{Convergence guarantee of PreFira}
\label{sec:positive-theory}

In \cref{thm:prefira-theory-master}, we establish the convergence rate of
PreFira under \cref{ass:objective,ass:oracle}. The bound is independent of
the projection rank and matrix dimensions.

\begin{theorem}
\label{thm:prefira-theory-master}
Under \cref{ass:objective,ass:oracle} with $L>0$, for any
$\beta_1,\beta_2,\rho\in[0,1)$, $\varepsilon,\alpha>0$,
$1\le r\le\min\{m,n\}$, stepsize $0<\eta\le c/L$
(with $c$ specified in \hyperref[eq:fixed-proof-window]{Appendix~\ref*{app:prefira-rates}}),
and integer refresh interval $\tau\ge 1/(L\eta)$, PreFira satisfies
\begin{equation}
\label{eq:master-order}
 \frac1T\sum_{t=0}^{T-1}\E[\frob{\nabla f(W_t)}^2]
 \le \mathcal O\!\left(\frac{\Delta_0}{\eta T}+L\eta\sigma^2\right)
 \qquad\text{for all } T\ge2.
\end{equation}
Here $c>0$ and all implicit constants depend only on $G,\beta_1,\beta_2,\rho,\varepsilon$, and $\alpha$.
\end{theorem}

\begin{corollary}
\label{cor:sqrt-rate}
Under the same assumptions as in \cref{thm:prefira-theory-master},
if $\Delta_0>0$ and we further let
\begin{equation}
\label{eq:sqrt-rate-parameters}
 \eta=\left(\frac{L}{c}+\sigma\sqrt{\frac{LT}{\Delta_0}}\right)^{-1},
 \qquad
 \tau=\left\lceil\frac{1}{L\eta}\right\rceil,
\end{equation}
then PreFira converges at a rate of
\begin{equation}
\label{eq:sqrt-rate}
 \frac1T\sum_{t=0}^{T-1}\E[\frob{\nabla f(W_t)}^2]=\mathcal O\!\left(
   \sqrt{\frac{L\Delta_0\sigma^2}{T}}+\frac{L\Delta_0}{T}
 \right).
\end{equation}
\end{corollary}

\begin{remark}
\label{rem:deterministic-rate}
When $\sigma=0$, \cref{thm:prefira-theory-master,cor:sqrt-rate}
yield the deterministic rate $\mathcal O(L\Delta_0/T)$ with $\eta=c/L$,
matching the rate of standard SGD with exact gradients.
\end{remark}

\begin{remark}
\label{rem:any-projector-error-feedback}
In fact, the convergence results in \cref{thm:prefira-theory-master,cor:sqrt-rate}
are independent of the strategy used to select the projection matrix.
Any measurable choice of $P_t$, including one based on the current stochastic
gradient, is valid as long as $P_t$ has orthonormal columns and remains fixed
between refreshes.
In comparison, GoLore's convergence guarantee relies on sampling projection
matrices uniformly from the Stiefel manifold~\citep{he2025subspace}.
This independence from the projection strategy gives PreFira convergence
guarantees similar to those of methods with error feedback~\citep{karimireddy2019errorfeedback}. However, conventional error feedback requires an additional full-dimensional
buffer, which limits memory savings.
For example, LDAdam~\citep{robert2025ldadam} must retain the full-dimensional
gradient buffer across iterations to store the accumulated error.
Even with per-layer updates, LDAdam also has to keep the memory before computing each layer's gradient.
PreFira requires no full-dimensional error buffer, so it not only guarantees
convergence across projection strategies but also preserves the memory savings
of per-layer updates.
\end{remark}

\section{Experiments}
\label{sec:task-experiments}

In this section, we conduct pretraining and fine-tuning experiments to test
whether PreFira, designed to address Fira's non-convergence, also improves
model performance in practice.We compare PreFira with Fira, SubTrack++, GaLore, and AdamW. For fine-tuning,
we also include GoLore and LDAdam. We pretrain on NVIDIA RTX 4090 GPUs and
fine-tune on NVIDIA A100 GPUs. Our implementation uses Adam, Fira's norm-growth limiter and matrix-branch scaling factor $\alpha_G$
(\cref{alg:prefira-unified} in Appendix~\ref{app:practical-prefira}).

For pretraining, we tune the peak learning rate over
$\{5\times10^{-4},10^{-3},5\times10^{-3}\}$ for SubTrack++ and fix it at
$0.01$ for Fira and PreFira. In our fine-tuning experiments, we select the
learning rate from $\{1,2,3,4\}\times10^{-5}$. We use $\rho=0.8$ for PreFira
in both settings (Appendix~\ref{app:task-experiments}).

\subsection{LLaMA Pretraining}

\noindent\textbf{Setup.}
We pretrain LLaMA-60M for 10,000 steps ($r\in\{16,64,128\}$) and
LLaMA-130M for 20,000 steps ($r=256$) on C4 English. We use a global batch
of 512 sequences of 256 tokens each and refresh the projection basis every 200 steps.

\noindent\textbf{Results.}
As illustrated in \cref{tab:llama-ranks}, PreFira achieves the lowest final
validation perplexity (PPL) across all four configurations.
The largest improvement over Fira occurs on LLaMA-60M at rank 64,
where PPL drops from 31.591 to 31.438.
Appendix~\ref{app:ablation-details} examines the effects of $\rho$ and momentum
transport.

\begin{table}[H]
\centering
\caption{\textbf{Validation PPL ($\downarrow$) on C4.}
GaLore and AdamW results are from \citet{chen2025fira}.}
\label{tab:llama-ranks}
\setlength{\tabcolsep}{5pt}
\begin{tabular}{@{}ccccccc|c@{}}
\toprule
Model & Dimension & Rank & PreFira & Fira & SubTrack++ & GaLore & AdamW\\
\midrule
LLaMA-60M  & 256 & 16  & \textbf{32.659} & 32.734 & 34.383 & 56.61 & 34.06\\
           &     & 64  & \textbf{31.438} & 31.591 & 32.389 & 40.24 & 34.06\\
           &     & 128 & \textbf{31.269} & 31.305 & 31.927 & 34.88 & 34.06\\
\midrule
LLaMA-130M & 768 & 256 & \textbf{23.327} & 23.380 & 24.992 & 25.36 & 25.08\\
\bottomrule
\end{tabular}
\end{table}

\subsection{RoBERTa-base Fine-tuning}

\noindent\textbf{Setup.}
We fine-tune RoBERTa-base on eight GLUE tasks for 30 epochs each
($r=4$, $\tau=500$). For our runs, we report the mean of the best validation
scores across three random seeds.

\noindent\textbf{Results.}
As illustrated in \cref{tab:roberta-glue}, PreFira achieves the highest
average score among low-memory methods (86.15), exceeding Fira by 0.40 points.
PreFira scores higher than Fira on six of eight tasks, with the largest gain
on MNLI ($+1.47$ points). Here, we regard AdamW and LDAdam as \textit{higher-memory algorithms} because they consume much more GPU memory than textit{low-memory} ones, as illustrated in \cref{tab:llama2-7b-memory-ac}, an empirical memory profiling result for LLaMA2-7B fine-tuning. 

\begin{table}[H]
\caption{\textbf{GLUE validation scores ($\uparrow$).}
Bold marks the best score among low-memory methods.
AdamW, GaLore, and GoLore@20\% results are from \citet{he2025subspace}.}
\label{tab:roberta-glue}
\centering
\setlength{\tabcolsep}{5pt}
\begin{tabular}{@{}l|ccccccccc@{}}
\toprule
Method & CoLA & STS-B & MRPC & RTE & SST-2 & MNLI & QNLI & QQP & Avg \\
\midrule
\multicolumn{10}{@{}l}{\textit{Higher-memory algorithms}} \\
AdamW & 62.07 & 90.18 & 92.25 & 78.34 & 94.38 & 87.59 & 92.46 & 91.90 & 86.15 \\
LDAdam & 62.66 & 90.97 & 92.72 & 80.87 & 94.57 & 87.49 & 92.59 & 91.70 & 86.70 \\
\midrule
\multicolumn{10}{@{}l}{\textit{Low-memory algorithms}} \\
GaLore & 61.32 & 90.24 & 92.55 & 77.62 & \textbf{94.61} & 86.92 & 92.06 & 90.84 & 85.77 \\
GoLore@20\% & 61.66 & 90.55 & 92.93 & 78.34 & \textbf{94.61} & \textbf{87.02} & 92.20 & \textbf{90.91} & 86.03 \\
SubTrack++ & 62.36 & 90.73 & \textbf{93.10} & 79.42 & 93.81 & 85.39 & 91.56 & 89.42 & 85.72 \\
Fira & 63.15 & \textbf{90.77} & 92.23 & 79.78 & 94.11 & 84.77 & 91.78 & 89.38 & 85.75 \\
PreFira & \textbf{63.54} & \textbf{90.77} & 92.48 & \textbf{80.51} & 93.88 & 86.24 & \textbf{92.23} & 89.57 & \textbf{86.15} \\
\bottomrule
\end{tabular}
\end{table}

\section{Conclusion and Limitations}
\label{sec:conclusion}

In this work, we establish the non-convergence of Fira through two
counterexamples arising from zero scaling and same-sample coupling.
To address these two failure mechanisms, we propose PreFira, which combines
historical prescaling with lower clipping. We establish convergence rates of
$\mathcal O(T^{-1/2})$ and $\mathcal O(T^{-1})$ in the stochastic and
deterministic settings, respectively, matching the standard rates of SGD.
Importantly, these guarantees hold independently of the projection strategy,
and PreFira requires no full-dimensional error-feedback buffer.
Experiments on LLaMA pretraining and RoBERTa-base fine-tuning demonstrate
that PreFira improves upon Fira while preserving its memory efficiency.

\noindent\textbf{Limitations.}
While our convergence analysis covers a wide range of projection strategies,
our study focuses on the Fira framework. Future work could explore whether
PreFira's residual correction mechanism, like error feedback, can be applied
to a broader class of memory-efficient optimizers.

\bibliographystyle{plainnat}
\bibliography{references/references.bib}

\clearpage
\onecolumn
\appendix

\setlength{\parskip}{2pt plus 0.5pt minus 0.5pt}
\setlength{\abovedisplayskip}{4pt plus 1pt minus 2pt}
\setlength{\belowdisplayskip}{4pt plus 1pt minus 2pt}
\setlength{\abovedisplayshortskip}{0pt plus 2pt}
\setlength{\belowdisplayshortskip}{2pt plus 1pt minus 1pt}
\setlength{\jot}{1.5pt}
\setlength{\intextsep}{5pt plus 2pt minus 2pt}
\setlength{\textfloatsep}{5pt plus 2pt minus 2pt}
\setlength{\floatsep}{5pt plus 2pt minus 2pt}

\section{PreFira Algorithm}
\label{app:practical-prefira}

For a total step \(T\), step size \(\eta>0\), rank \(r\), refresh period
\(\tau\), parameters \(\beta_1,\beta_2,\rho\in[0,1)\), stabilizer
\(\varepsilon>0\), and limiter threshold \(\gamma\ge1\), matrix branch scaling factor $\alpha_G>0$, the complete update is as follows. For the practical version, omit lines starting with {\color{blue}$\diamond$}. For the analytical version, omit lines starting with \color{black}$\diamond$.

\newcommand{\Prac}[1]{{\color{black}$\diamond$\ #1}}
\newcommand{\Anal}[1]{{\color{blue}$\diamond$\ #1}}

\begin{algorithm}[H]
	\caption{PreFira
		(\Prac{Practical View Only}\,/\,%
		\Anal{Analytical View Only})}
	\label{alg:prefira-unified}
	\footnotesize
	\begin{algorithmic}[1]
		\Require $W_0\in\mathbb R^{m\times n},T,\eta,r,\tau,
		\beta_1,\beta_2,\rho,\varepsilon$;
		\Prac{$\gamma$, $\alpha_G>0$};
		\Anal{$\alpha>0$}
		\State $M_{-1},V_{-1},h_{-1}\gets0$;
		$P_{-1}\gets0_{m\times r}$;
		\Prac{$\ell_0\gets1$};
		\Anal{$\widetilde V_{-1}\gets0$}
		\For{$t=0,\ldots,T-1$}
		\State Obtain the stochastic gradient $G_t$
		\State $P_t\gets
		\begin{cases}
			\operatorname{TopSVD}_r(G_t), & t\bmod\tau=0,\\
			P_{t-1},                    & \text{otherwise}
		\end{cases}$
		\State $R_t\gets P_t^\top G_t$;
		$E_t\gets G_t-P_tR_t$
		
		\Statex \hspace{\algorithmicindent}
		\textbf{Moment transport and adaptive normalization}
		\State $M_t\gets
		\beta_1P_t^\top P_{t-1}M_{t-1}+(1-\beta_1)R_t$
		\State $V_t\gets
		\beta_2V_{t-1}+(1-\beta_2)R_t^{\circ2}$
		\State \Prac{$N_t\gets
			\dfrac{\sqrt{1-\beta_2^{t+1}}}{1-\beta_1^{t+1}}
			M_t\oslash(\sqrt{V_t}+\varepsilon)$}
		\State \Anal{$\widetilde V_t\gets
			\max\{\widetilde V_{t-1},V_t\}$}
		\State \Anal{$N_t\gets
			\dfrac{\sqrt{1-\beta_2^{t+1}}}{1-\beta_1^{t+1}}
			M_t\oslash(\sqrt{\widetilde V_t}+\varepsilon)$}
		
		\Statex \hspace{\algorithmicindent}
		\textbf{Historical prescaling and residual correction}
		\State $q_{t,j}\gets
		\dfrac{\|N_{t,:,j}\|_2}
		{\|R_{t,:,j}\|_2+\varepsilon}$,
		\quad $j=1,\ldots,n$
		\State $b_0\gets q_0$ \quad if $t=0$
		\State \Prac{$E_t^{\rm sc}\gets
			E_t\operatorname{diag}(b_t)$}
		\State \Prac{$\ell_t\gets
			\dfrac{\gamma}{
				\max\!\left\{
				\dfrac{\|E_t^{\rm sc}\|_{\rm F}}
				{\|\widehat E_{t-1}\|_{\rm F}+\varepsilon},
				\gamma
				\right\}}$
			\quad if $t\ge1$}
		\State \Prac{$\widehat E_t\gets\ell_tE_t^{\rm sc}$}
		\State \Anal{$\widehat E_t\gets E_t\operatorname{diag}
			\bigl(\max\{\alpha\mathbf1,b_t\}\bigr)$}
		
		\Statex \hspace{\algorithmicindent}
		\textbf{Parameter update and history commitment}
		\State \Anal{$W_{t+1}\gets
			W_t-\eta(P_tN_t+\widehat E_t)$}
      \State \Prac{$W_{t+1}\gets
			W_t-\alpha_G\eta(P_tN_t+\widehat E_t)$}
		\State $h_t\gets\rho h_{t-1}+(1-\rho)q_t$
		\State $b_{t+1}\gets h_t/(1-\rho^{t+1})$
		\Comment{freeze before the next gradient sample}
		\EndFor
		\State \Return $W_T$
	\end{algorithmic}
\end{algorithm}

\FloatBarrier

\section{Convergence analysis of PreFira}
\label{app:positive-proof}

We prove \cref{thm:prefira-theory-master,cor:sqrt-rate} under
\cref{ass:objective,ass:oracle}. At each refresh, we allow any orthonormal
basis $P_t$ chosen measurably from the history and the current sample.
Between refreshes, $P_t$ remains fixed.

The main difficulty is that both the adaptive denominator and the refreshed
basis may depend on the current stochastic gradient. We first separate the
terms arising from these two sources of dependence in
\cref{lem:virtual-recursion}. We then bound their cumulative effect over
$w=\lceil 1/(L\eta)\rceil$ consecutive steps in \cref{lem:prefira-window}.
Since $w\le\tau$, each window contains at most one refresh. This allows us
to bound the error in a fixed basis on either side of the refresh, without
introducing a factor of $r$ or $n$. Finally, we use this bound to derive
a descent inequality for a second virtual iterate.

\subsection{Notation and uniform bounds}
\label{app:prefira-bounds}

Throughout the proof, $\|\cdot\|$ denotes the Frobenius norm for matrices
and the Euclidean norm for vectors. Following \cref{ass:oracle}, we denote
the stochastic gradient in \cref{alg:prefira} by $\widehat G_t$.
We write $\E_t[\cdot]=\E[\cdot\mid\F_t^-]$,
$g_t=\nabla f(W_t)$, $\xi_t=\widehat G_t-g_t$, and $Q_t=P_tP_t^\top$.
For the analytical update in \cref{alg:prefira-unified},
let
\begin{equation}
 \label{eq:prefira-theory-gamma}
 c_t=\frac{\sqrt{1-\beta_2^{t+1}}}{1-\beta_1^{t+1}},\qquad
 \Gamma_t=c_t(\sqrt{\widetilde V_t}+\varepsilon)^{\circ-1},\qquad
 N_t=\Gamma_t\Had M_t ,
\end{equation}
where $\widetilde V_t$ is the entrywise running maximum of $V_t$.
Recall that $R_t=P_t^\top\widehat G_t$ and
$\bar M_{t-1}=P_t^\top P_{t-1}M_{t-1}$. The update in \cref{alg:prefira}
can then be written as
\begin{equation}
 \label{eq:actual-direction}
 \begin{aligned}
 M_t&=\beta_1\bar M_{t-1}+(1-\beta_1)R_t,\\
 W_{t+1}&=W_t-\eta\big[P_tN_t+(I-Q_t)\widehat G_tK_t\big].
 \end{aligned}
\end{equation}
We initialize the moments at zero and set $P_{-1}=0$ and $N_{-1}=0$.
To bound the coefficients of the two terms in the update, define
\begin{equation}
 \label{eq:theory-constants}
 \bar\gamma=\frac{1}{(1-\beta_1)\varepsilon},\qquad
 \mu=\min\!\left\{\alpha,\frac{\sqrt{1-\beta_2}}{G+\varepsilon}\right\},
 \qquad
 \Lambda=\max\!\left\{1,\alpha,\bar\gamma,\frac{G}{\varepsilon^2}\right\}.
\end{equation}

\begin{lemma}[Bounds on the momentum and scaling coefficients]
\label{lem:state-bounds}
For all $t\ge0$ and all $i,j$, almost surely,
\begin{equation}
 \label{eq:state-bounds}
 \|M_t\|\le (1-\beta_1^{t+1})G,\qquad
 \mu\le(\Gamma_t)_{ij}\le\bar\gamma,\qquad
 \mu\le k_{t,j}\le\Lambda .
\end{equation}
Moreover, $K_t$ is $\F_t^-$-measurable for every $t\ge1$.
\end{lemma}

\begin{proof}
Since $P_t^\top$ and $P_t^\top P_{t-1}$ are contractions, it follows from
\eqref{eq:actual-direction} and \cref{ass:oracle} that
\[
 \|M_t\|\le\beta_1\|M_{t-1}\|+(1-\beta_1)G
 \le (1-\beta_1)\sum_{s=0}^t\beta_1^{t-s}G
 =(1-\beta_1^{t+1})G .
\]
Also, $\|R_t\|\le G$ implies that every entry of $V_t$ and
$\widetilde V_t$ lies in $[0,G^2]$. Substituting these bounds and
$\sqrt{1-\beta_2}\le c_t\le(1-\beta_1)^{-1}$ into \eqref{eq:prefira-theory-gamma}
gives the bounds on $\Gamma_t$.

It remains to bound $K_t$. By the first inequality in \eqref{eq:state-bounds},
\[
 \|N_t\|\le\frac{c_t}{\varepsilon}\|M_t\|
 \le\frac{\sqrt{1-\beta_2^{t+1}}}{\varepsilon}G
 \le\frac{G}{\varepsilon}.
\]
Hence $0\le q_{t,j}=\|(N_t)_{:,j}\|/(\|(R_t)_{:,j}\|+\varepsilon)
\le G/\varepsilon^2$. For $t\ge1$, unrolling \eqref{eq:prefira-ema} gives
\[
 b_t=\sum_{s=0}^{t-1}\frac{(1-\rho)\rho^{t-1-s}}{1-\rho^t}q_s
 \quad\text{if }0<\rho<1,\qquad
 b_t=q_{t-1}\quad\text{if }\rho=0 .
\]
In either case, $b_t$ is a convex combination of past ratios. Thus $K_t$
is $\F_t^-$-measurable and $k_{t,j}=\max\{\alpha,b_{t,j}\}$ satisfies
\eqref{eq:state-bounds}. The same bounds hold at $t=0$ for either
$b_0=\mathbf 1$ or $b_0=q_0$.
\end{proof}

\subsection{Bounds on the accumulated squared norms}
\label{app:prefira-energy}

To control the error due to changes in $\Gamma_t$, we will need a bound on
the sum of squared momentum norms in terms of the true gradients. For a
fixed horizon $T$, let
\begin{equation}
 \label{eq:energy-definitions}
 \mathcal S_T=\sum_{t=0}^{T-1}\E[\|g_t\|^2],\qquad
 \mathcal B_T=\mathcal S_T+T\sigma^2 .
\end{equation}
In the following, unless otherwise specified, we let sums over $t$ run from $0$ to $T-1$ for convenience.

\begin{lemma}[Sum of squared momentum norms]
\label{lem:moment-energy}
Under \cref{ass:oracle}, we have
\begin{equation}
 \label{eq:total-moment-update-energy}
 \sum_t\E[\|M_t\|^2]\le\sum_t\E[\|\widehat G_t\|^2]\le\mathcal B_T .
\end{equation}
\end{lemma}

\begin{proof}
By convexity of the squared norm and the contraction properties of the
projection and momentum transport,
\[
 \|M_t\|^2
 \le\beta_1\|\bar M_{t-1}\|^2+(1-\beta_1)\|R_t\|^2
 \le\beta_1\|M_{t-1}\|^2+(1-\beta_1)\|\widehat G_t\|^2 .
\]
Taking expectations and summing over $t$ gives
\[
 \sum_t\E[\|M_t\|^2]
 \le\beta_1\sum_t\E[\|M_t\|^2]
     +(1-\beta_1)\sum_t\E[\|\widehat G_t\|^2] ,
\]
where we used $M_{-1}=0$ and added the nonnegative term
$\beta_1\E[\|M_{T-1}\|^2]$ to the right hand side. Rearranging gives the first inequality in
\eqref{eq:total-moment-update-energy}. The second follows by summing
$\E_t[\|\widehat G_t\|^2]=\|g_t\|^2+\E_t[\|\xi_t\|^2]\le\|g_t\|^2+\sigma^2$
in expectation.
\end{proof}

\subsection{Entrywise variation of the adaptive coefficients}
\label{app:prefira-variation}

Although $\widetilde V_t$ is entrywise nondecreasing, the bias correction
$c_t$ need not be monotone. We therefore bound the variation of these two
factors separately. For convenience, set $\Gamma_{-1}=\Gamma_0$.

\begin{lemma}[Total variation of each adaptive coefficient]
\label{lem:gamma-tv}
For every coordinate $(i,j)$, almost surely,
\begin{equation}
 \label{eq:gamma-tv-square}
 \sum_{t=0}^{T-1}|(\Gamma_t-\Gamma_{t-1})_{ij}|\le 3\bar\gamma .
\end{equation}
\end{lemma}

\begin{proof}
Write $\Gamma_t=c_tS_t$, where
$S_t=(\sqrt{\widetilde V_t}+\varepsilon)^{\circ-1}$.
By monotonicity of $\widetilde V_t$,
\[
 \sum_{t=1}^{T-1}|(S_t-S_{t-1})_{ij}|
 =(S_0)_{ij}-(S_{T-1})_{ij}\le 1/\varepsilon .
\]
For the bias correction, write $c_t=u_tv_t$ with
$u_t=\sqrt{1-\beta_2^{t+1}}$ and $v_t=(1-\beta_1^{t+1})^{-1}$.
Since $0\le u_{t-1}\le u_t\le1$ and $1\le v_t\le v_{t-1}\le(1-\beta_1)^{-1}$,
\[
 \sum_{t=1}^{T-1}|c_t-c_{t-1}|
 \le (1-\beta_1)^{-1}\sum_{t=1}^{T-1}(u_t-u_{t-1})
      +\sum_{t=1}^{T-1}(v_{t-1}-v_t)
 \le\frac{2}{1-\beta_1}.
\]
Combining the two estimates, we obtain
\[
 \sum_{t=1}^{T-1}|(\Gamma_t-\Gamma_{t-1})_{ij}|
 \le (1-\beta_1)^{-1}\sum_{t=1}^{T-1}|(S_t-S_{t-1})_{ij}|
      +\frac{1}{\varepsilon}\sum_{t=1}^{T-1}|c_t-c_{t-1}|
 \le\frac{3}{(1-\beta_1)\varepsilon}.
\]
The term at $t=0$ vanishes by the definition of $\Gamma_{-1}$.
\end{proof}

\subsection{A virtual iterate for momentum}
\label{app:prefira-virtual}

We next rewrite \eqref{eq:actual-direction} to separate the contribution of
the current gradient from the errors due to changes in $\Gamma_t$ and $P_t$.
Let $\mathcal R=\{t\in\{0,\ldots,T-1\}:\tau\mid t\}$ denote the set of refresh
steps, including $t=0$. Replacing $\Gamma_t$ by $\Gamma_{t-1}$ in the
projected component leads to the linear operator
\begin{equation}
 \label{eq:historical-operator}
 A_t(U)=P_t\big[\Gamma_{t-1}\Had(P_t^\top U)\big]+(I-Q_t)UK_t .
\end{equation}
For any $U,V\in\R^{m\times n}$, we have
\[
 \ip{V}{A_t(U)}
 =\sum_{i,j}(\Gamma_{t-1})_{ij}(P_t^\top V)_{ij}(P_t^\top U)_{ij}
 +\sum_j k_{t,j}\ip{(I-Q_t)V_{:,j}}{(I-Q_t)U_{:,j}} .
\]
The right-hand side is symmetric in $U$ and $V$, so $A_t$ is self-adjoint.
Taking $V=U$ and using \cref{lem:state-bounds} together with
$\|P_t^\top U\|^2+\|(I-Q_t)U\|^2=\|U\|^2$ gives
\begin{equation}
 \label{eq:operator-ellipticity}
 \mu\|U\|^2\le\ip{U}{A_t(U)}\le\Lambda\|U\|^2,\qquad
 \|A_t(U)\|\le\Lambda\|U\| .
\end{equation}

For $t\notin\mathcal R$, all three matrices $P_t$, $\Gamma_{t-1}$ and $K_t$
are $\F_t^-$-measurable. Thus $\E_t[A_t(\xi_t)]=A_t(\E_t[\xi_t])=0$ by
\cref{ass:oracle}. At a refresh, $P_t$ may depend on $\xi_t$, so we include
only the noise from steps between refreshes in
\begin{equation}
 \label{eq:operator-centering}
 Z_t=\mathbf 1_{\{t\notin\mathcal R\}}A_t(\xi_t),
 \qquad \E_t [Z_t]=0 .
\end{equation}

To remove the momentum term from the recursion between refreshes, define
\begin{equation}
 \label{eq:virtual-X}
 X_t=W_t-\frac{\eta\beta_1}{1-\beta_1}P_{t-1}N_{t-1},\qquad
 \|X_t-W_t\|\le\eta d\|M_{t-1}\|,\qquad d=\frac{\beta_1\bar\gamma}{1-\beta_1} ,
\end{equation}
where the inequality follows from \cref{lem:state-bounds}.

\begin{lemma}[Recursion for $X_t$]
\label{lem:virtual-recursion}
We have $X_0=W_0$ and
\begin{equation}
 \label{eq:virtual-recursion}
 X_{t+1}=X_t-\eta[A_t(g_t)+Z_t]+\eta H_t,\qquad H_t=C_t+F_t ,
\end{equation}
where
\begin{align}
 C_t&=\frac{1}{1-\beta_1}P_t\big[(\Gamma_{t-1}-\Gamma_t)\Had M_t\big],
 \label{eq:prefira-drift}\\
 F_t&=\frac{\beta_1}{1-\beta_1}\big[P_{t-1}N_{t-1}
       -P_t(\Gamma_{t-1}\Had\bar M_{t-1})\big]
       -\mathbf 1_{\{t\in\mathcal R\}}A_t(\xi_t).
 \label{eq:prefira-refresh-error}
\end{align}
In particular, $F_t=0$ for $t\notin\mathcal R$.
\end{lemma}

\begin{proof}
By \eqref{eq:actual-direction} and \eqref{eq:virtual-X}, we have
\begin{align*}
 X_{t+1}
 &=W_t-\eta(1-\beta_1)^{-1}P_t(\Gamma_t\Had M_t)-\eta(I-Q_t)\widehat G_tK_t\\
 &=W_t-\eta(1-\beta_1)^{-1}P_t(\Gamma_{t-1}\Had M_t)
        -\eta(I-Q_t)\widehat G_tK_t+\eta C_t\\
 &=W_t-\frac{\eta\beta_1}{1-\beta_1}P_t(\Gamma_{t-1}\Had\bar M_{t-1})
        -\eta A_t(\widehat G_t)+\eta C_t ,
\end{align*}
where the first equality uses $1+\beta_1/(1-\beta_1)=(1-\beta_1)^{-1}$, the second follows from
\eqref{eq:prefira-drift}, and the last uses the recursion for $M_t$. Substituting
$W_t=X_t+\frac{\eta\beta_1}{1-\beta_1}P_{t-1}N_{t-1}$ and
$\widehat G_t=g_t+\xi_t$ gives \eqref{eq:virtual-recursion}.

If $t\notin\mathcal R$, then $P_t=P_{t-1}$ and
$\bar M_{t-1}=M_{t-1}$. The two momentum terms in
\eqref{eq:prefira-refresh-error} therefore cancel. At $t=0$, we have
$X_0=W_0$, $C_0=0$ and $F_0=-A_0(\xi_0)$, so the recursion also covers
initialization with $b_0=q_0$.
\end{proof}

\subsection{Cumulative error over a sliding window}
\label{app:prefira-windows}

The error $H_t$ in \eqref{eq:virtual-recursion} need not have zero
conditional mean. To control its contribution to the descent bound, we
first estimate weighted sums of $H_t$ over consecutive steps.

Let $w=\lceil 1/(L\eta)\rceil$. Since $\tau$ is an integer,
$\tau\ge1/(L\eta)$ implies $w\le\tau$. For each $t$, define
\[
 I_t=\{\max(0,t-w+1),\ldots,t\},\qquad
 B=\frac{4(3\bar\gamma)^2}{(1-\beta_1)^2}+16d^2+4\Lambda^2 .
\]

\begin{lemma}[Cumulative error]
\label{lem:prefira-window}
For any deterministic weights satisfying $|\lambda_{t,s}|\le1$, we have
\begin{equation}
 \label{eq:prefira-window}
 \sum_t\E\left[\left\|\sum_{s\in I_t}\lambda_{t,s}H_s\right\|^2\right]
 \le Bw\mathcal B_T .
\end{equation}
\end{lemma}

\begin{proof}
Fix $t$. We bound the contributions of $C_s$ and $F_s$ separately.

\emph{Variation of the adaptive coefficients.}
Since $w\le\tau$, the window $I_t$ consists of at most two intervals
on each of which the basis is fixed. Consider one such interval $I$,
and let $v_{s,ij}=(\Gamma_{s-1}-\Gamma_s)_{ij}$. By
\eqref{eq:prefira-drift} and orthonormality of the common basis,
\begin{align*}
 \left\|\sum_{s\in I}\lambda_{t,s}C_s\right\|^2
 &=\frac{1}{(1-\beta_1)^2}\sum_{i,j}\left|\sum_{s\in I}
      \lambda_{t,s}v_{s,ij}(M_s)_{ij}\right|^2\\
 &\le\frac{1}{(1-\beta_1)^2}\sum_{i,j}\left(\sum_{s\in I}|v_{s,ij}|\right)^2
                    \sum_{s\in I}|(M_s)_{ij}|^2
\le\frac{(3\bar\gamma)^2}{(1-\beta_1)^2}\sum_{s\in I}\|M_s\|^2 ,
\end{align*}
where the first inequality uses Cauchy--Schwarz and $|\lambda_{t,s}|\le1$,
and the second follows from \cref{lem:gamma-tv}. Applying the variation
bound before summing over $(i,j)$ leaves the squared Frobenius norm of
$M_s$, with no factor of $rn$. Combining the two possible intervals gives
\[
 \left\|\sum_{s\in I_t}\lambda_{t,s}C_s\right\|^2
 \le \frac{2(3\bar\gamma)^2}{(1-\beta_1)^2}\sum_{s\in I_t}\|M_s\|^2 .
\]

\emph{Error at a refresh.}
By \eqref{eq:prefira-refresh-error}, \eqref{eq:operator-ellipticity} and
$\|\bar M_{s-1}\|\le\|M_{s-1}\|$, we have
$\|F_s\|\le 2d\|M_{s-1}\|+\Lambda\|\xi_s\|$ for $s\in\mathcal R$.
Since $I_t$ contains at most one such $s$ and $F_s$ vanishes elsewhere,
\[
 \left\|\sum_{s\in I_t}\lambda_{t,s}F_s\right\|^2
 \le\sum_{s\in I_t}\big(8d^2\|M_{s-1}\|^2+2\Lambda^2\|\xi_s\|^2\big).
\]

Combining the preceding bounds using $\|U+V\|^2\le2\|U\|^2+2\|V\|^2$,
taking expectations and summing over $t$, we obtain
\begin{align*}
 \sum_t\E\left[\left\|\sum_{s\in I_t}\lambda_{t,s}H_s\right\|^2\right]
 &\le \frac{4(3\bar\gamma)^2}{(1-\beta_1)^2}w\sum_s\E[\|M_s\|^2]\\
 &\quad+16d^2w\sum_s\E[\|M_{s-1}\|^2]
       +4\Lambda^2w\sum_s\E[\|\xi_s\|^2]\\
 &\le Bw\mathcal B_T .
\end{align*}
The first inequality uses the fact that each $s$ belongs to at most $w$
windows. The second follows from \cref{lem:moment-energy}, $M_{-1}=0$
and $\sum_s\E[\|\xi_s\|^2]\le T\sigma^2\le\mathcal B_T$.
\end{proof}

\subsection{Averaging the error over past steps}
\label{app:prefira-averaging}

By \cref{lem:prefira-window}, averaging $H_t$ over $w$ steps gives a
bound of $B\mathcal B_T/w$ on the sum of squared norms in expectation.
To exploit this bound, we seek an iterate whose update replaces $H_t$
in \eqref{eq:virtual-recursion} by this average. Set $H_s=0$ for $s<0$
and define
\begin{equation}
 \label{eq:prefira-corrected}
 Y_t=X_t-\eta\sum_{j=1}^{w-1}\left(1-\frac jw\right)H_{t-j},
 \qquad
 \bar H_t=\frac1w\sum_{j=0}^{w-1}H_{t-j}.
\end{equation}
The correction uses only past errors, so $Y_t$ is $\F_t^-$-measurable
and $Y_0=W_0$. Subtracting the corrections at two consecutive steps gives
\[
 (Y_{t+1}-X_{t+1})-(Y_t-X_t)
 =-\eta\left(1-\frac1w\right)H_t
   +\frac{\eta}{w}\sum_{j=1}^{w-1}H_{t-j}
 =\eta(\bar H_t-H_t).
\]
Adding this identity to \eqref{eq:virtual-recursion} yields
\begin{equation}
 \label{eq:prefira-averaged}
 Y_{t+1}-Y_t=-\eta[A_t(g_t)+Z_t-\bar H_t].
\end{equation}

To apply smoothness at $Y_t$, we also need to control the difference
between $\nabla f(Y_t)$ and $g_t$, as well as the squared step length.
We collect these estimates in the following lemma.

\begin{lemma}[Estimates for the virtual iterate]
\label{lem:prefira-averaged}
Let $p_t=\nabla f(Y_t)$. Then
\begin{align}
 \sum_t\E[\|\bar H_t\|^2]&\le B L\eta\mathcal B_T,
 \label{eq:prefira-mean-error}\\
 \sum_t\E[\|p_t-g_t\|^2]&\le (2d^2+4B)L\eta\mathcal B_T,
 \label{eq:prefira-shift-error}\\
 \sum_t\E[\|Y_{t+1}-Y_t\|^2]&\le 2\eta^2(\Lambda^2+B)\mathcal B_T .
 \label{eq:prefira-step-energy}
\end{align}
\end{lemma}

\begin{proof}
As $w=\lceil 1/(L\eta)\rceil$ and $0<L\eta\le1$, we have $1/w\le L\eta$ and
$L\eta w\le1+L\eta\le2$. The first inequality and \eqref{eq:prefira-window} give
\[
 \sum_t\E[\|\bar H_t\|^2]
 =\frac1{w^2}\sum_t\E\left[\left\|\sum_{s\in I_t}H_s\right\|^2\right]
 \le\frac{B}{w}\mathcal B_T\le B L\eta\mathcal B_T .
\]

To prove \eqref{eq:prefira-shift-error}, apply \cref{lem:prefira-window}
again with $\lambda_{t,t}=0$ and $\lambda_{t,s}=1-(t-s)/w$ for $s<t$
in $I_t$. By \eqref{eq:prefira-corrected}, this gives
$\sum_t\E[\|Y_t-X_t\|^2]\le\eta^2 Bw\mathcal B_T$.
Moreover, \eqref{eq:virtual-X} and \cref{lem:moment-energy} imply
$\sum_t\E[\|X_t-W_t\|^2]\le\eta^2d^2\mathcal B_T$. Hence, by $L$-smoothness,
\begin{align*}
 \sum_t\E[\|p_t-g_t\|^2]
 &\le 2L^2\sum_t\E\big[\|Y_t-X_t\|^2+\|X_t-W_t\|^2\big]\\
 &\le 2(L\eta)^2(Bw+d^2)\mathcal B_T
 \le (4B+2d^2)L\eta\mathcal B_T .
\end{align*}
Thus the choice of $w$ makes both $1/w$ and $(L\eta)^2w$ of order $L\eta$.

Finally, $A_t(g_t)+Z_t$ equals $A_t(g_t)$ at a refresh and
$A_t(\widehat G_t)$ otherwise. In either case, \eqref{eq:operator-ellipticity}
and \cref{ass:oracle} give
$\E_t[\|A_t(g_t)+Z_t\|^2]\le\Lambda^2(\|g_t\|^2+\sigma^2)$.
Substituting this bound and \eqref{eq:prefira-mean-error} into
\eqref{eq:prefira-averaged} yields
\begin{align*}
 \sum_t\E[\|Y_{t+1}-Y_t\|^2]
 &\le 2\eta^2\sum_t\E\big[\|A_t(g_t)+Z_t\|^2+\|\bar H_t\|^2\big]\\
 &\le 2\eta^2(\Lambda^2+B L\eta)\mathcal B_T
 \le 2\eta^2(\Lambda^2+B)\mathcal B_T ,
\end{align*}
which proves \eqref{eq:prefira-step-energy}.
\end{proof}

\subsection{Descent of the virtual iterate}
\label{app:prefira-descent}

We now apply the smoothness inequality to \eqref{eq:prefira-averaged}.
Since $p_t$ is $\F_t^-$-measurable, \eqref{eq:operator-centering} implies
$\E_t\left[\ip{p_t}{Z_t}\right]=\ip{p_t}{\E_t [Z_t]}=0$. Taking conditional expectations
therefore gives
\[
 \E_t [f(Y_{t+1})]
 \le f(Y_t)+\eta\,\E_t\left[\ip{p_t}{\bar H_t-A_t(g_t)}\right]
      +\frac L2\E_t[\|Y_{t+1}-Y_t\|^2] .
\]
All terms are integrable by \cref{ass:oracle}
and \cref{lem:state-bounds}.

To bound the inner product, we use the self-adjointness of $A_t$ and
\eqref{eq:operator-ellipticity} to obtain
\begin{align*}
 -2\ip{p_t}{A_t(g_t)}
 &=\ip{p_t-g_t}{A_t(p_t-g_t)}
   -\ip{p_t}{A_t(p_t)}-\ip{g_t}{A_t(g_t)}\\
 &\le\Lambda\|p_t-g_t\|^2-\mu\|p_t\|^2-\mu\|g_t\|^2 .
\end{align*}
By Young's inequality,
$2\ip{p_t}{\bar H_t}\le\mu\|p_t\|^2+\|\bar H_t\|^2/\mu$.
Adding these two inequalities cancels the terms involving $\|p_t\|^2$ and
leaves
\[
 \ip{p_t}{\bar H_t-A_t(g_t)}
 \le -\frac\mu2\|g_t\|^2+\frac\Lambda2\|p_t-g_t\|^2
      +\frac{1}{2\mu}\|\bar H_t\|^2 .
\]
Substituting this estimate into the descent inequality, taking expectations
and summing over $t$ gives
\begin{align}
 \frac\mu2\mathcal S_T
 &\le \frac{\Delta_0}{\eta}
  +\frac\Lambda2\sum_t\E[\|p_t-g_t\|^2]
  +\frac1{2\mu}\sum_t\E[\|\bar H_t\|^2]
  +\frac{L}{2\eta}\sum_t\E[\|Y_{t+1}-Y_t\|^2] \notag\\
 &\le \frac{\Delta_0}{\eta}+C L\eta(\mathcal S_T+T\sigma^2),
 \label{eq:accumulated-good-descent}
\end{align}
where the first inequality uses
$f(Y_0)-\E [f(Y_T)]\le f(W_0)-f_\star=\Delta_0$.
The second follows from \cref{lem:prefira-averaged} and
\eqref{eq:energy-definitions} with
\begin{equation}
 \label{eq:prefira-descent-constant}
 C=\Lambda(d^2+2B)+\frac{B}{2\mu}+\Lambda^2+B .
\end{equation}

\subsection{Proofs of the convergence guarantees}
\label{app:prefira-rates}

\begin{proof}[Proof of \cref{thm:prefira-theory-master}]
Rearranging \eqref{eq:accumulated-good-descent} yields
\[
 \left(\frac{\mu}{2}-C L\eta\right)\mathcal S_T
 \le \frac{\Delta_0}{\eta}+C L\eta T\sigma^2 .
\]
Choose
\begin{equation}
 \label{eq:fixed-proof-window}
 c=\min\left\{1,\frac{\mu}{4C}\right\}.
\end{equation}
For $0<\eta\le c/L$, we have $L\eta\le1$ and
$\mu/2-C L\eta\ge\mu/4$. Moreover, $\tau\ge1/(L\eta)$ ensures that
$w\le\tau$, as required by \cref{lem:prefira-window}. Dividing by
$\mu T/4$ gives
\begin{equation}
 \label{eq:master-bound}
 \frac{\mathcal S_T}{T}
 \le \frac{4\Delta_0}{\mu\eta T}+\frac{4C}{\mu}L\eta\sigma^2 .
\end{equation}
By \eqref{eq:theory-constants} and \eqref{eq:prefira-descent-constant},
$\mu$ and $C$ depend only on $G,\beta_1,\beta_2,\rho,\varepsilon$, and
$\alpha$. Thus \eqref{eq:master-order} holds uniformly in $m,n$, and $r$.
\end{proof}

\begin{proof}[Proof of \cref{cor:sqrt-rate}]
For $\Delta_0>0$, the choices in \eqref{eq:sqrt-rate-parameters} satisfy
$0<\eta\le c/L$ and $\tau=\lceil 1/(L\eta)\rceil\ge1/(L\eta)$.
It remains to bound the two terms in \eqref{eq:master-bound}.
Substituting the stepsize gives
\[
 \frac{\Delta_0}{\eta T}
 =\frac{\Delta_0}{T}\left(\frac Lc+\sigma\sqrt{\frac{LT}{\Delta_0}}\right)
 =\frac{L\Delta_0}{cT}+\sqrt{\frac{L\Delta_0\sigma^2}{T}} .
\]
For $\sigma>0$, we also have
\[
 L\eta\sigma^2
 \le \frac{L\sigma^2}{\sigma\sqrt{LT/\Delta_0}}
 =\sqrt{\frac{L\Delta_0\sigma^2}{T}} .
\]
When $\sigma=0$, the variance term vanishes and $\eta=c/L$.
Combining these estimates with \eqref{eq:master-bound} proves
\eqref{eq:sqrt-rate}.
\end{proof}


\section{Proofs for the Fira counterexamples}
\label{app:counterexample-proof}

\subsection{Proof of the first counterexample}
\label{app:standard-fira-counterexample-proof}

For completeness, we restate the instance used by the theorem. Let
$n\ge2$, fix a rank $1\le r\le n-1$, and let
$W\in\R^{n\times n}$. For $L>0$, define the
smooth lower-bounded loss
\begin{equation}
 f(W)=\frac L2\operatorname{tr}(W^\top e_1e_1^\top W)
 =\frac L2\opnorm{e_1^\top W}^{2},\qquad
 \nabla f(W)=Le_1e_1^\top W.
 \label{eq:standard-fira-objective}
\end{equation}
Fix $\sigma>0$. Let $(\xi_t)_{t\ge0}$ be independent Rademacher variables and set
\begin{equation}
 \widetilde\sigma=\frac{\sigma}{\sqrt{n(n-1)/2}},
 \qquad D=\diag(0,1,\sqrt2,\ldots,\sqrt{n-1}).
 \label{eq:standard-fira-noise}
\end{equation}
The stochastic oracle is
\begin{equation}
 \widehat G_t=\nabla f(W_t)+\xi_t\widetilde\sigma D.
 \label{eq:standard-fira-oracle}
\end{equation}
It is conditionally unbiased, and its noise has fixed conditional variance
\begin{equation}
 \E\!\left[\frob{\widehat G_t-\nabla f(W_t)}^2\mid\F_t^-\right]
 =\widetilde\sigma^2\sum_{j=1}^{n-1}j=\sigma^2.
 \label{eq:standard-fira-variance}
\end{equation}
Initialize at
\begin{equation}
 W_0=\lambda e_1e_1^\top,\qquad
 0<\lambda<\frac{\widetilde\sigma}{L}.
 \label{eq:standard-fira-init}
\end{equation}
Under the induction hypothesis, the task-bearing column satisfies
\begin{equation}
 P_t^\top e_1=0
 \ \Longrightarrow\ R_{t,:,1}=N_{t,:,1}=0,\quad
 E_{t,:,1}=L\lambda e_1\ne0,\quad
 q_{t,1}=0, \quad q_{t,1}E_{t,:,1}=0. 
 \label{eq:standard-fira-zero-scale}
\end{equation}

The loss is nonnegative and $L$-smooth. The induction below freezes
$e_1^\top W_t=\lambda e_1^\top$, giving $\|\widehat G_t\|_{\mathrm F}\le L\lambda+\sigma$
and verifying the standing oracle bound.

\begin{proof}
Induct on $e_1^\top W_t=\lambda e_1^\top$. The diagonal oracle has singular values
$L\lambda,\widetilde\sigma,\sqrt2\widetilde\sigma,\ldots,
\sqrt{n-1}\widetilde\sigma$. Since $L\lambda<\widetilde\sigma$ and $r<n$,
every refreshed leading subspace lies in $e_1^\perp$; reuse preserves this.
Zero-initialized moments in column one give
\cref{eq:standard-fira-zero-scale}. All other residual columns also have
zero first row. Scaling and the limiter preserve these zeros, while
$e_1^\top P_tN_t=0$. Thus the complete update has zero first row,
closing the induction and giving $\|\nabla f(W_t)\|_{\mathrm F}^2=L^2\lambda^2$.
\end{proof}

Zero-initialized exponential moving average (EMA) and historical scaling, and
a zero-initialized AMSGrad maximum, preserve the same zero task-column state.

\subsection{The second counterexample}
\label{app:true-feedback-proof}

Let $e_1,e_2$ be the coordinate vectors in $\R^2$.
Let
$a=1/2$, $b=3/2$, and
$Q=b/\varepsilon^2$, and set
\begin{equation}
Y=1+\Lambda Q,\qquad u_0=2Y+1.
\label{eq:disabled-anchor-choice}
\end{equation}
where $\Lambda$ is chosen in  \cref{eq:amsgrad-Lambda-choice}.
Define a five-column task matrix and oracle by
\begin{equation}
 C_{:,1:4}=\begin{pmatrix}1&1&1&1\\1&-1&1&-1\end{pmatrix},
 \quad C_{:,5}=0,
 \quad W_0=z_0C/8,
\label{eq:disabled-oracle-objective}
\end{equation}
where the objective is defined directly by
\begin{equation}
 f(W)=
 \begin{cases}
  0,&\langle C,W\rangle\le-1,\\
  (\langle C,W\rangle+1)^2/4,&-1<\langle C,W\rangle<1,\\
  \langle C,W\rangle,&\langle C,W\rangle\ge1.
 \end{cases}
 \label{eq:linear-smooth-loss}
\end{equation}

For an independent Rademacher variable $\delta_t$,
\begin{equation}
 G_{t,:,1:4}=G_t^{\rm target}:= \begin{pmatrix}y_t&y_t&y_t&y_t\\r_t&-r_t&r_t&-r_t\end{pmatrix},\qquad
 G_{t,:,5}=\delta_t\begin{pmatrix}0\\u_0\end{pmatrix}.
\label{eq:disabled-oracle}
\end{equation}
The variables ${y_t,r_t}$ are defined in \cref{eq:amsgrad-centered-residual,eq:real-loop-inputs} below, respectively.

The fifth column is a zero task column whose only role is to make the
second row the unique leading singular direction. It contributes no residual
update because the residual projector removes that row.

\begin{proposition}[Oracle reduction]
\label{prop:disabled-embedding}
For the oracle in
\cref{eq:disabled-oracle-objective,eq:disabled-oracle}, rank-one Fira with {the norm-growth limiter disabled} and canonical orientation satisfies the oracle
assumption and has exactly the scalar recurrence
\cref{eq:real-loop-inputs,eq:closed-counterexample-state,eq:real-loop-scales,eq:true-feedback-score}.
\end{proposition}

\begin{proof}
The pieces defining $f$ and their first derivatives agree at
$\langle C,W\rangle=\pm1$. Thus $f$ is $C^1$ with
$\nabla f(W)=h(\langle C,W\rangle)C$, where $h$ is defined in
\cref{eq:real-loop-inputs}. Since $h$ is nondecreasing, lies in $[0,1]$,
and is $1/2$-Lipschitz, $f$ is convex, nonnegative, and satisfies
\[
 \frob{\nabla f(U)-\nabla f(V)}
 \le\tfrac12\frob C^2\frob{U-V}=4\frob{U-V}.
\]
By the definition of
$\mu_t$, $\E[y_t\mid\F_t^-]=h(z_t)$; independence and centering of $\xi_t$
and $\delta_t$ give
\begin{equation}
 \E[G_t\mid\F_t^-]=h(z_t)C,\qquad
 P_t=e_2,
\label{eq:disabled-oracle-properties}
\end{equation}
with the canonical rank-one orientation. The two rows of
$G_t$ are orthogonal. Their {squared} norms are $4y_t^2$
and $4r_t^2+u_0^2$, respectively. Since $|y_t|\le Y$, $u_0>2Y$, and
$|r_t|\le b$, the second is strictly larger on every sample path;
hence the leading left singular vector is $e_2$, and reuse preserves it.
Moreover,
\begin{align}
 \E[\frob{G_t-h(z_t)C}^2\mid\F_t^-]
 &\le 4\Lambda^2Q^2+1+u_0^2,\nonumber\\
 \frob{G_t}^2
 &\le 4(Y^2+b^2)+u_0^2
 \quad\text{almost surely}.
\label{eq:disabled-oracle-bounds}
\end{align}
For the exact reduction, the four target columns have the pair symmetry
\begin{equation}
N_{t,1:4}=(n_t,-n_t,n_t,-n_t),
\qquad
 q_{t,1}=\cdots=q_{t,4}=\kappa_t.
\label{eq:disabled-target-pair-symmetry}
\end{equation}
The fifth anchor column has zero task coefficient and its residual is removed
by $I-e_2e_2^\top$. Thus the update direction
 $D_t=P_tN_t+E_t{\diag(q_t)}$ obeys
\begin{equation}
 \langle C,D_t\rangle
 =4(n_t+y_t\kappa_t)
 =A_t.
\label{eq:disabled-feedback-exact-alignment}
\end{equation}
Taking the inner product of the parameter update with $C$
gives the stated scalar closure, including the first step and every refresh
period.
\end{proof}

\paragraph{Exact recursion.}
Let $\xi_t$ be independent and uniform on $[-1/2,1/2]$, and let $z_t=\langle C,W_t\rangle$ denote
the task coordinate. Initialize
$m_{-1}=v_{-1}=\widetilde v_{-1}=0$. Let
\begin{equation}
 \mu_t=\E[\kappa_t\mid\F_t^-],\qquad
 y_t=h(z_t)-\Lambda\bigl(\kappa_t-\mu_t\bigr),
 \label{eq:amsgrad-centered-residual}
\end{equation}
where $\Lambda$ is {chosen} in  \cref{eq:amsgrad-Lambda-choice}.  The recursion is
\begin{gather}
 h(x)=\min\{1,\max\{0,(x+1)/2\}\},\qquad r_t=h(z_t)+\xi_t,
 \label{eq:real-loop-inputs}\\
 m_t=\beta_1m_{t-1}+(1-\beta_1)r_t,\qquad
 v_t=\beta_2v_{t-1}+(1-\beta_2)r_t^2{,}
 \label{eq:closed-counterexample-state} \qquad
 \widetilde v_t=\max\{\widetilde v_{t-1},v_t\}\\
 c_t=\frac{\sqrt{1-\beta_2^{t+1}}}{1-\beta_1^{t+1}},\qquad
 n_t=c_t\frac{m_t}{\sqrt{\widetilde v_t}+\varepsilon},\qquad
 \kappa_t=\frac{|n_t|}{|r_t|+\varepsilon}.
 \label{eq:real-loop-scales}
\end{gather}
Define the score and then commit the coordinate update:
\begin{equation}
 A_t=4(n_t+y_t\kappa_t),
 \label{eq:true-feedback-score}\quad
 z_{t+1}=z_t-\eta A_t.
\end{equation}

\subsection{Negative drift}
\label{app:proof-of-thm-1}

{In this subsection and the next, we consider the auxiliary process
obtained by replacing $h(z_t)$ by $1$ for all $t\ge0$ in
\cref{eq:amsgrad-centered-residual,eq:real-loop-inputs}.
Thus $r_t=1+\xi_t$ are i.i.d.\ uniform on $[a,b]$, and $\mu_t$ is
computed by averaging $\kappa_t$ over this input given the auxiliary
history $\F_t^-$. We denote the score by $A_t^{\mathrm{lin}}$ and
omit the superscript on the other variables.}
Let
$\nu_t=\operatorname{Var}\!\left(\kappa_t\mid\F_t^-\right)$
for the zero-initialized scalar recursion in
\cref{eq:closed-counterexample-state,eq:real-loop-scales}.

\begin{lemma}
\label{lem:amsgrad-scale-variance}
There is a deterministic constant
$\nu_\star>0$, depending only on
$(\beta_1,\beta_2,\varepsilon)$, such that
\begin{equation}
 \frac1T\sum_{t=0}^{T-1}\nu_t\longrightarrow\nu_\star\quad\text{almost surely}.
 \label{eq:amsgrad-scale-variance-limit}
\end{equation}
\end{lemma}

\begin{proof}
Arbitrarily long runs with \(r_t\) arbitrarily close to
\(b\) occur almost surely, so the monotone AMSGrad state satisfies
\(\widetilde v_t\to b^2\). Let
\[
 s(m)=\operatorname{Var}_{R\sim\operatorname{Unif}[a,b]}
 \left(\frac{\beta_1m+(1-\beta_1)R}{(b+\varepsilon)(R+\varepsilon)}\right).
\]
which measures the variation with given history momentum $m$.
To make this comparison explicit, extend the iid input sequence to negative
times, drive the stationary version with the same samples, and write
\[
 \bar m_{t-1}=(1-\beta_1)\sum_{j\ge0}\beta_1^j r_{t-1-j}.
\]
For $t\ge1$, the zero-initialized recursion satisfies
\(\lvert m_{t-1}-\bar m_{t-1}\rvert\le b\beta_1^t\).  For each fixed
pre-sample state, the conditional scale as a function of the fresh $R$ is
uniformly Lipschitz in $m_{t-1}$ and $c_t$, and every denominator is at least
$\varepsilon$.  Moreover,
\(\max\{\widetilde v_{t-1},\beta_2v_{t-1}+(1-\beta_2)R^2\}\to b^2\) uniformly in
\(R\in[a,b]\), because $\beta_2v_{t-1}+(1-\beta_2)R^2\le b^2$ and
$\widetilde v_{t-1}\to b^2$.  Hence the conditional variance differs from
\(s(\bar m_{t-1})\) by a quantity tending to zero, and therefore by a
sequence with Ces\`aro mean tending to $0$.  The ergodic theorem may then be applied to the
stationary sequence $s(\bar m_{t-1})$.
For \(\beta_1=0\), this function is strictly positive.  For
\(\beta_1>0\), it can vanish only at
\(m=(1-\beta_1)\varepsilon/\beta_1\), where the displayed fractional
function is constant in \(R\).  The stationary law of \(m\) has no atoms,
so \(\E s(m)>0\).  The ergodic theorem gives the stated limit with
\(\nu_\star=\E s(m)>0\).
\end{proof}

\begin{proposition}
\label{prop:negative-plateau}
\label{prop:adverse-alignment}
Choose the finite constant \(\Lambda\) in
\cref{eq:amsgrad-centered-residual} so that, with
\(Q=b/\varepsilon^2\) and \(C_0=b/\varepsilon+Q\),
\begin{equation}
 \Lambda\nu_\star\ge C_0+1.
 \label{eq:amsgrad-Lambda-choice}
\end{equation}
Then the recursion satisfies
\begin{equation}
 \limsup_{T\to\infty}\frac1T\sum_{t=0}^{T-1}A_t^{\mathrm{lin}}
 \le -1
 \quad\text{almost surely}.
 \label{eq:feedback-negative-means}
\end{equation}
\end{proposition}

\begin{proof}
Conditional unbiasedness of the centered
residual and the definition of \(\mu_t\), together with {$h\equiv1$ in the
auxiliary process}, give
\begin{equation}
 \E\left[n_t+y_t\kappa_t\mid\F_t^-\right]
 =\E[n_t\mid\F_t^-]+\mu_t-\Lambda\nu_t \le C_0-\Lambda\nu_t.
 \label{eq:amsgrad-conditional-drift}
\end{equation}
The score is uniformly bounded, so its martingale difference from the
conditional mean obeys the bounded martingale strong law.  Averaging
\cref{eq:amsgrad-conditional-drift} and using
\cref{eq:amsgrad-scale-variance-limit,eq:amsgrad-Lambda-choice} gives
\(\limsup_TT^{-1}\sum_{t<T}A_t^{\mathrm{lin}}\le-1\).
\end{proof}

\subsection{A strong law from zero initialization}

\begin{lemma}
 \label{prop:zero-init-plateau}
 For every fixed parameter choice {satisfying \cref{eq:amsgrad-Lambda-choice}}, the linear-input process with zero moments and
 the actual bias factor obeys
 \begin{equation}
 \frac1T\sum_{t<T}A_t^{\mathrm{lin}}
 \longrightarrow\bar A\le-1
 \quad\text{almost surely}.
 \label{eq:zero-initialized-plateau-average}
 \end{equation}
 Here $\bar A$ is the deterministic stationary mean defined below.
\end{lemma}

\begin{proof}
The zero-initialized process is not stationary. We first prove a strong law for a
stationary comparison process by finite-window approximation, then transfer it to
the {zero-initialized auxiliary} process while controlling the initialization and AMSGrad errors.

Work on the two-sided product space carrying independent inputs
$(r_t)_{t\in\mathbb Z}$, each uniform on $[a,b]$. Define
\begin{equation}
 \bar m_t=(1-\beta_1)\sum_{j\ge0}\beta_1^j r_{t-j},
 \qquad
 \bar n_t=\frac{\bar m_t}{b+\varepsilon},
 \qquad
 \bar\kappa_t=\frac{|\bar n_t|}{r_t+\varepsilon}.
 \label{eq:zero-init-stationary-comparison}
\end{equation}
{The limiting AMSGrad state $b^2$ gives the denominator $b+\varepsilon$}, and the limiting bias
factor is one. With $\mathcal H_{t-1}=\sigma(r_s:s\le t-1)$, set
\begin{equation}
 \bar\mu_t=\E[\bar\kappa_t\mid\mathcal H_{t-1}],
 \quad
 \bar y_t=1-\Lambda(\bar\kappa_t-\bar\mu_t),
 \quad
 \bar A_t=4(\bar n_t+\bar y_t\bar\kappa_t),
 \quad \bar A=\E\bar A_0.
 \label{eq:zero-init-stationary-score}
\end{equation}
All scales in this comparison are bounded by $Q=b/\varepsilon^2$, and
$|\bar y_t|\le Y=1+\Lambda Q$, so the scores are bounded.

For the finite-window approximation, replace $\bar m_t$ by
\[
 m_t^{(K)}=(1-\beta_1)\sum_{j=0}^K\beta_1^j r_{t-j},
 \qquad K\ge0,
\]
and define $n_t^{(K)},\kappa_t^{(K)},\mu_t^{(K)},y_t^{(K)}$, and
$A_t^{(K)}$ by the same formulas. The omitted first-moment tail is at most
$b\beta_1^{K+1}$, hence
\[
 |\bar n_t-n_t^{(K)}|\le\frac{b\beta_1^{K+1}}{b+\varepsilon},
 \qquad
 |\bar\kappa_t-\kappa_t^{(K)}|
 \le\frac{b\beta_1^{K+1}}{(b+\varepsilon)(a+\varepsilon)}.
\]
The second inequality uses the one-Lipschitz absolute-value map. Integrating the
same bound gives the corresponding bound for $|\bar\mu_t-\mu_t^{(K)}|$ and then
for $|\bar y_t-y_t^{(K)}|$. Thus
\begin{equation}
 |\bar A_t-A_t^{(K)}|
 \le\frac{4b\beta_1^{K+1}}{b+\varepsilon}
 \left(1+\frac{Y+2\Lambda Q}{a+\varepsilon}\right).
 \label{eq:zero-init-window-score-bound}
\end{equation}
For fixed $K$, the truncated score is a bounded function of the finite window
$(r_{t-K},\ldots,r_t)$. Applying the strong law separately in the $K+1$
residue classes gives
\[
 \frac1T\sum_{t<T}A_t^{(K)}\longrightarrow\E A_0^{(K)}
 \quad\text{almost surely}.
\]
Letting first $T\to\infty$ and then $K\to\infty$ proves
$T^{-1}\sum_{t<T}\bar A_t\to\bar A$ almost surely.

For the {zero-initialized auxiliary} process, AMSGrad is nondecreasing and bounded by
$b^2$. Arbitrarily long blocks of inputs in $[b-\delta,b]$ occur almost surely,
so
\begin{equation}
 \widetilde v_t\longrightarrow b^2\quad\text{almost surely}.
 \label{eq:zero-init-amsgrad-limit}
\end{equation}
Coupling the first moment with $\bar m_t$ gives
\[
 |m_t-\bar m_t|\le b\beta_1^{t+1},
 \qquad
 |c_t-1|\le\frac{\beta_1^{t+1}+\beta_2^{t+1}}{1-\beta_1}.
\]
Uniformly over the fresh input $u\in[a,b]$, this yields
\begin{equation}
 \sup_{u\in[a,b]}|n_t(u)-\bar n_t(u)|
 \le\frac{b|c_t-1|}{\varepsilon}
     +\frac{b\beta_1^{t+1}}{\varepsilon}
     +\frac{b\bigl(b-\sqrt{\widetilde v_{t-1}}\bigr)}{\varepsilon^2}
 =:e_t\longrightarrow0\quad\text{almost surely}.
 \label{eq:zero-init-direction-comparison}
\end{equation}
Therefore
\[
 |\kappa_t-\bar\kappa_t|, |\mu_t-\bar\mu_t|\le\frac{e_t}{a+\varepsilon},
 \qquad
 |y_t-\bar y_t|\le\frac{2\Lambda e_t}{a+\varepsilon}.
\]
Since $|c_tm_t|\le b$, the actual scales are bounded by $Q$ and
$|y_t|\le Y$. Decomposing the score difference gives
\begin{equation}
 |A_t^{\mathrm{lin}}-\bar A_t|
 \le4\left(1+\frac{Y+2\Lambda Q}{a+\varepsilon}\right)e_t
 \longrightarrow0\quad\text{almost surely}.
 \label{eq:zero-init-score-comparison}
\end{equation}
Its Ces\`aro mean vanishes, so the actual averages converge to $\bar A$.
Finally, conditional centering gives
\[
 \bar A=4\left(\E\bar n_t+\E\bar\kappa_t-\Lambda\nu_\star\right)
 \le4(C_0-\Lambda\nu_\star)\le-4\le-1,
\]
by \cref{eq:amsgrad-Lambda-choice}. This proves the lemma.
\end{proof}

\subsection{Proofs of main theorems}

\begin{lemma}
	\label{lem:feedback-excursion-quantile}
	Fix the scalar parameters and let
	$\mathbb N_0=\{0,1,2,\ldots\}$. Define
	\begin{equation}
		\mathcal M=\sup_{T\in\mathbb N_0}
		\sum_{t=0}^{T-1}\bigl(A_t^{\mathrm{lin}}+\frac12\bigr).
		\label{eq:feedback-maximal-excursion}
	\end{equation}
	The empty sum equals zero. Then $\mathcal M$ is measurable, $\mathcal M\ge0$, and
	$\mathcal M<\infty$ almost surely. For every $p\in(0,1)$ the integer
	\begin{equation}
		M_p=\min\{m\in\mathbb N_0:\mathbb P(\mathcal M\le m)\ge p\}
		\label{eq:feedback-excursion-quantile}
	\end{equation}
	exists and is finite and deterministic. The same $\mathcal M,M_p$ apply for
	every learning rate, every initial coordinate,
	and every refresh period, with the scalar parameters fixed.
\end{lemma}

\begin{proof}
The supremum is countable, hence measurable. By
\cref{prop:zero-init-plateau,eq:feedback-negative-means}, the average of
 $A_t^{\mathrm{lin}}+\tfrac12$ has limsup at most $-\tfrac12$.
The partial sums therefore tend to $-\infty$, so their
supremum is finite almost surely. Since $\mathbb P(\mathcal M\le m)\uparrow1$, the deterministic
integer $M_p$ exists. By definition,
\begin{equation}
 \sum_{t<T}A_t^{\mathrm{lin}}\le \mathcal M-\frac12T
 \quad\text{for all }T\ge0.
 \label{eq:feedback-comparison-prefix}
\end{equation}
\end{proof}

\begin{proof}[Proof of \cref{thm:true-feedback-nonconvergence}]
Use the objective in \cref{eq:linear-smooth-loss} and the oracle in
\cref{eq:disabled-oracle}, whose smoothness, oracle bounds, and exact scalar
reduction follow from \cref{prop:disabled-embedding}.
The only obstruction to using the negative-drift estimate is a possible exit
from the linear region. We first couple the actual recursion to the
linear-input process up to that exit, then use the maximal-excursion bound
to rule out the exit with the required probability.

Fix $\eta>0$ and $z_0>1$, and define
\begin{equation}
 \tau_{\rm exit}=\inf\{t\in\mathbb N_0:z_t\le1\},\qquad
 \inf\varnothing=\infty.
 \label{eq:feedback-first-exit-time}
\end{equation}
Couple the two scalar processes on the same noises, both with zero initial
moments. Induct using the state at the start of time $t$.
For $t<\tau_{\rm exit}$, $z_t>1$, so $h(z_t)=1$.
Equality of the previous moments then gives equality of the input, moment
update, bias correction, direction, scale, and score at time $t$.
In particular, if the exit is finite, the update at
$t=\tau_{\rm exit}-1$ is computed from the pre-exit state, even though it
may produce $z_{\tau_{\rm exit}}\le1$.
Summing the exact scalar updates therefore gives
\begin{equation}
 z_T=z_0-\eta\sum_{t=0}^{T-1}A_t^{\mathrm{lin}}
 \qquad(0\le T\le\tau_{\rm exit}),
 \label{eq:linear-preexit-sum}
\end{equation}
with every finite $T$ allowed if $\tau_{\rm exit}=\infty$.

On a path with $z_0>1+\eta \mathcal M$, combine
\cref{eq:linear-preexit-sum,eq:feedback-comparison-prefix} to get
\begin{equation}
 z_T\ge z_0-\eta \mathcal M+\dfrac12\eta T
 >1+\dfrac12\eta T\qquad(T\le\tau_{\rm exit}).
 \label{eq:feedback-first-exit-bound}
\end{equation}
A finite exit contradicts this bound at $T=\tau_{\rm exit}$, so it holds
for all $T$. For prescribed $\eta>0$ and $p<1$, choose deterministically
\begin{equation}
 z_p=1+\eta(M_p+1),\qquad \Omega_p=\{\mathcal M\le M_p\}.
 \label{eq:linear-deterministic-initialization}
\end{equation}
This event has probability at least $p$, and the strict initial inequality
holds for every $z_0\ge z_p$ and every refresh
period. On it, $f(W_t)=z_t\to\infty$ and $\nabla f(W_t)=C$ has squared
norm $8$. On intersecting with the common probability-one strong-law event,
$\liminf_{t\to\infty}z_t/t\ge\eta>0$ as well.
\end{proof}

Lastly, the scaling factors in the four task-bearing columns
are almost surely strictly positive at every iteration:
conditional on $\F_t^-$,
$m_t=\beta_1m_{t-1}+(1-\beta_1)(h(z_t)+\xi_t)$
has a continuous distribution, so
$\mathbb P(m_t=0\mid\F_t^-)=0$; taking a countable union over
$t$ gives $q_{t,j}=\kappa_t>0$ for all $t\ge0$ and
$j=1,\ldots,4$ almost surely.

\subsection{Oracles for \cref{rem:true-feedback-limiter}}
\label{app:oracle-of-second-counterexample}
                        
The choice of $\xi_t,r_t$ and $y_t$ is the one in
\cref{eq:amsgrad-centered-residual,eq:real-loop-inputs}. On the linear region $z_t>1$,
$r_t\in[a,b]$, and the direction satisfies
$|n_t|\le b/\varepsilon$ and $\kappa_t\le Q$.
The coefficient $\Lambda$ is selected in
\cref{prop:negative-plateau}; 
The constants below are chosen after fixing
$(\beta_1,\beta_2,\varepsilon,\gamma)$. Define
\begin{equation}
	s_{\mathcal L}(\beta)
	=\sqrt{\frac{1-\beta}{1+\beta}(1-\beta^{2\mathcal L})}.
	\label{eq:feedback-history-norm}
\end{equation}
Choose a finite power of two $\mathcal L\ge2$ such that
\begin{equation}
	\frac{\beta_1^{\mathcal L}}{s_{\mathcal L}(\beta_1)}
	<\frac{\gamma^{1/4}-1}{\gamma^{1/4}+1}.
	\label{eq:feedback-period-choice}
\end{equation}
Such an $\mathcal L$ exists since $\beta_1^\mathcal L\to0$ and
$s_{\mathcal L}(\beta_1)\to\sqrt{(1-\beta_1)/(1+\beta_1)}>0$. Set

\begin{equation}
 Y=1+\Lambda Q, \quad
 d=\frac{2\varepsilon}{\sqrt{1-\beta_2}(\gamma^{1/4}-1)}.
	\label{eq:feedback-d-choice}
\end{equation}
For $p\ge1$, define
\begin{equation}
	\phi_p(\beta_2)=
	\frac{d\sqrt{1-\beta_2^p}}{d\sqrt{1-\beta_2^p}+\varepsilon}.
	\label{eq:feedback-phi}
\end{equation}
Choose the auxiliary residual amplitude
\begin{equation}
 q=\frac{4YQ}
 { (\gamma-\sqrt\gamma)\sqrt{2\mathcal L}}
 \times\frac{d+\varepsilon}
 {[s_{\mathcal L}(\beta_1)-\beta_1^\mathcal L]\phi_1(\beta_2)},
	\label{eq:feedback-q-choice}
\end{equation}
and a purely projected anchor amplitude
\begin{equation}
 u=\sqrt{4Y^2+2\mathcal Lq^2+1},\qquad n=5+2\mathcal L.
	\label{eq:feedback-anchor-choice}
\end{equation}

\paragraph{Complete oracle construction.}
Let $h_0,\ldots,h_{\mathcal L-1}\in\{\pm1\}^{\mathcal L}$ be the
rows of a Sylvester Hadamard matrix. It has orthogonal rows.

Use the objective $f$ in \cref{eq:linear-smooth-loss}, with the task matrix
and initial point defined by
\begin{equation}
	C_{:,1:4}=\begin{pmatrix}1&1&1&1\\1&-1&1&-1\end{pmatrix},\quad
	C_{:,5:n}=0,\quad
	W_0=z_0C/8.
	\label{eq:objective-matrix}
\end{equation}
Thus $\frob C^2=8$ and $\langle C,W_0\rangle=z_0$. Let $\delta_t$ be an independent
Rademacher sequence, independent of $({\xi_s})_{s\ge0}$, and write
$z_t=\langle C,W_t\rangle$.
For $j=1,\ldots,\mathcal L$ put $c_j^+=2j+3$, $c_j^-=2j+4$ and define
\begin{equation}
	G_{t,:,1:4}=G_t^{\mathrm{target}},\qquad
	G_{t,:,(c_j^+,c_j^-)}=
	\delta_t h_{t\bmod \mathcal L,j}
	\begin{pmatrix}q&q\\d&-d\end{pmatrix},\qquad
	G_{t,:,n}=\delta_t\begin{pmatrix}0\\u\end{pmatrix}.
	\label{eq:complete-embedded-oracle}
\end{equation}
The phase $t\bmod \mathcal L$ is deterministic and starts at zero.

\begin{lemma}
 \label{lem:active-fixed-subspace}
 The loss in \cref{eq:objective-matrix} is convex, nonnegative, and $C^1$
 with a $4$-Lipschitz gradient
 $\nabla f(W)=h(\langle C,W\rangle)C$. Along the zero-initialized
 trajectories considered below,
 \begin{align}
  \E[G_t\mid\F_t^-]&=h(z_t)C=\nabla f(W_t),\label{eq:feedback-unbiased}\\
  \E[\frob{G_t-h(z_t)C}^2\mid\F_t^-]
  &\le4\Lambda^2Q^2+1+2\mathcal L(q^2+d^2)+u^2,\label{eq:feedback-variance}\\
  \frob{G_t}^2&\le4[b^2+Y^2]+2\mathcal L(q^2+d^2)+u^2.
  \label{eq:feedback-oracle-bound}
 \end{align}
 The leading left projector is uniquely $e_2e_2^\top$ on every sample path
 along these trajectories.
 With the stated orientation, every refresh period gives $P_t=e_2$.
\end{lemma}

\begin{proof}
The objective has the same form and $\frob C^2=8$ as in
\cref{eq:linear-smooth-loss}, so the smoothness argument in
\cref{prop:disabled-embedding} gives the stated properties.
By the definition of $\mu_t$,
$\E[y_t\mid\F_t^-]=h(z_t)$; independence of $\xi_t$ and $\delta_t$ gives
the remaining conditional means.  Since $|r_t|\le b$ and $|y_t|\le Y$,
we have $|y_t-h(z_t)|\le\Lambda Q$ and $|r_t-h(z_t)|\le1/2$,
which give the displayed variance and norm bounds.  Paired columns make
the rows orthogonal, with
\begin{equation}
 \|G_{t,1,:}\|_2^2=4y_t^2+2\mathcal Lq^2,\qquad
 \|G_{t,2,:}\|_2^2=4r_t^2+2\mathcal Ld^2+u^2.
 \label{eq:feedback-row-energies}
\end{equation}
Their difference, second minus first, satisfies
\begin{equation}
 4r_t^2-4y_t^2+2\mathcal L(d^2-q^2)+u^2\ge4r_t^2+2\mathcal Ld^2+1>0
 \label{eq:feedback-spectral-gap}
\end{equation}
by \cref{eq:feedback-anchor-choice}. Thus every oriented leading vector
is $e_2$, and reuse preserves it.
\end{proof}

\paragraph{All projected moments.}
Since $P_t=e_2$, the projected row and target residual are
\begin{align}
 R_{t,1:4}&=(r_t,-r_t,r_t,-r_t),\qquad R_{t,n}=u\delta_t,\nonumber\\
 R_{t,(c_j^+,c_j^-)}&=d\delta_t h_{t\bmod \mathcal L,j}(1,-1)\quad(1\le j\le \mathcal L),
 \label{eq:feedback-entire-projected-row}\\
 E_{t,:,1:4}&=\begin{pmatrix}y_t&y_t&y_t&y_t\\0&0&0&0\end{pmatrix}.
 \label{eq:feedback-target-raw-block}
\end{align}
Duplicated pairs and zero initialization give
\begin{equation}
 \begin{aligned}
 M_{t,1:4}&=(m_t,-m_t,m_t,-m_t),\qquad
 V_{t,1:4}=(v_t,v_t,v_t,v_t),\\
 N_{t,1:4}&=(n_t,-n_t,n_t,-n_t),\qquad
 q_{t,1}=\cdots=q_{t,4}=\kappa_t.
 \end{aligned}
 \label{eq:exact-target-pair-symmetry}
\end{equation}
The scalars obey \cref{eq:closed-counterexample-state,eq:real-loop-scales},
with the AMSGrad maximum in \cref{eq:closed-counterexample-state}.
To keep the entire auxiliary history explicit, let
$\mathsf e_0,\ldots,\mathsf e_{\mathcal L-1}$ denote the standard basis of
$\R^{\mathcal L}$ and define its coefficient vector
\begin{equation}
	\omega_t=(1-\beta_1)\sum_{s=0}^t\beta_1^{t-s}\delta_s\mathsf e_{s\bmod \mathcal L},
	\qquad\omega_{-1}=0.
	\label{eq:feedback-omega}
\end{equation}
Unrolling the moments and using $p=t+1$ gives
\begin{align}
 M_{t,c_j^+}&=d\sum_{k=0}^{\mathcal L-1}\omega_{t,k}h_{k,j},&
 V_{t,c_j^+}&=\widetilde V_{t,c_j^+}=d^2(1-\beta_2^p),\nonumber\\
	N_{t,c_j^+}&=\frac{\phi_p(\beta_2)}{1-\beta_1^p}
	\sum_{k=0}^{\mathcal L-1}\omega_{t,k}h_{k,j},&
	E_{t,:,c_j^+}&=q\delta_th_{t\bmod \mathcal L,j}e_1.
	\label{eq:feedback-auxiliary-states}
\end{align}
The negative partner has opposite $M,N$, the same $V$, and the same raw
residual. Next,
\begin{align}
	R_{t,n}&=u\delta_t,&M_{t,n}&=u(1-\beta_1)\sum_{s=0}^t\beta_1^{t-s}\delta_s,\nonumber\\
 V_{t,n}=\widetilde V_{t,n}&=u^2(1-\beta_2^{t+1}),&
	N_{t,n}&=c_t\frac{M_{t,n}}{u\sqrt{1-\beta_2^{t+1}}+\varepsilon}.
	\label{eq:feedback-anchor-states}
\end{align}

Let \(E_t^{\mathrm{sc}}\) denote the column-wise scaled residual
before the norm-growth limiter, namely
\(
E_t^{\mathrm{sc}}
={E_t}\operatorname{diag}(q_t),
\)
where \(q_t\) is the residual-scaling vector. The limiter output is
\(
\widehat E_t=\ell_t E_t^{\mathrm{sc}},
\)
with \(\ell_0=1\); thus \(\widehat E_t\) is the residual used in the
parameter update.

The exact complete pre-limiter norm can now be written:
\begin{equation}
	\frob{E_t^{\rm sc}}^2
	=4y_t^2(\kappa_t)^2
	+2q^2\sum_{j=1}^{\mathcal L}(q_{t,c_j^+})^2.
	\label{eq:feedback-complete-norm-expanded}
\end{equation}

\paragraph{The limiter never activates.}
\label{app:feedback-limiter-proof}

\begin{lemma}
	\label{lem:feedback-reservoir-norm}
	Let $\mathcal R_t$ be the Frobenius norm of the $2\mathcal L$
	scaled auxiliary residual columns before the limiter. For $p=t+1$,
	\begin{equation}
\mathcal R_t=\frac{q\sqrt{2\mathcal L}}{d+\varepsilon}
\frac{\opnorm{\omega_t}}{1-\beta_1^p}\phi_p(\beta_2),
\label{eq:feedback-reservoir-exact}
	\end{equation}
\begin{equation}
 \mathcal R_t
 \ge\frac{q\sqrt{2\mathcal L}}{d+\varepsilon}
 [s_{\mathcal L}(\beta_1)-\beta_1^{\mathcal L}]
 \phi_1(\beta_2)>0,
 \label{eq:feedback-reservoir-lower}
\end{equation}

	and, for every $t\ge1$,
	\begin{equation}
		\mathcal R_t<\sqrt\gamma\,\mathcal R_{t-1}.
		\label{eq:feedback-reservoir-growth}
	\end{equation}
\end{lemma}

\begin{proof}
Hadamard orthogonality gives
$\sum_j(\sum_k\omega_{t,k}h_{k,j})^2=\mathcal L\|\omega_t\|_2^2$, proving
\cref{eq:feedback-reservoir-exact}. Also
\[
 \left|\sum_k\omega_{t,k}h_{k,j}\right|
 \le \|\omega_t\|_1\le1-\beta_1^p,
\]
so $|N_{t,c_j^\pm}|\le\phi_p<1$, proving \cref{eq:feedback-reservoir-exact}.

For the normalized history, the first period $p=t+1\le \mathcal L$ has distinct
orthogonal coordinates, hence
\begin{equation}
 \frac{\|\omega_t\|_2}{1-\beta_1^p}
 =\sqrt{\frac{1-\beta_1}{1+\beta_1}\frac{1+\beta_1^p}{1-\beta_1^p}}.
 \label{eq:feedback-first-period}
\end{equation}
This is nonincreasing and at least $s_{\mathcal L}(\beta_1)$. For $t\ge \mathcal L-1$,
split the most recent $\mathcal L$ terms, whose norm is $s_{\mathcal L}(\beta_1)$,
from the older tail of norm at most $\beta_1^\mathcal L$. Therefore
\begin{equation}
 s_{\mathcal L}(\beta_1)-\beta_1^\mathcal L\le\|\omega_t\|_2
 \le s_{\mathcal L}(\beta_1)+\beta_1^\mathcal L.
 \label{eq:feedback-history-tail}
\end{equation}
These bounds prove the all-time lower bound. For $t\ge \mathcal L$, the ratio of
adjacent unnormalized norms is at most
$(s_{\mathcal L}(\beta_1)+\beta_1^\mathcal L)/(s_{\mathcal L}(\beta_1)-\beta_1^\mathcal L)<\gamma^{1/4}$ by
\cref{eq:feedback-period-choice}; normalization only decreases this ratio.
For $1\le t<\mathcal L$ the normalized ratio is at most one by
\cref{eq:feedback-first-period}. The remaining factor obeys
\[
 \frac{\phi_p}{\phi_{p-1}}\le1+\frac{\varepsilon}{d\sqrt{1-\beta_2}}
 \le1+\frac{\gamma^{1/4}-1}{2}<\gamma^{1/4}\quad(p\ge2).
\]
Multiplying proves \cref{eq:feedback-reservoir-growth} in both time ranges.
\end{proof}

\begin{proposition}
	\label{prop:limiter-reservoir}
	For the finite construction above, the complete Fira limiter satisfies
	$\ell_t=1$ for every $t$, every noise path, every
	initial coordinate, and every learning rate and refresh period.
\end{proposition}

\begin{proof}
 Let $\mathcal R_t$ be the un-limited auxiliary-block norm,
 $\mathcal T_t$ the norm of the four un-limited target residual
 columns, and $\widehat E_t$ the residual stored after applying
 the limiter. Since $|r_t|\le b$, $|y_t|\le Y$,
 and bias correction gives $|n_t|\le b/\varepsilon$,
\begin{equation}
 \mathcal T_t\le2YQ
 \le\frac{\gamma-\sqrt\gamma}{2}\inf_s\mathcal R_s.
 \label{eq:feedback-global-target-bound}
\end{equation}
 The choice of $q$ uses the lower bound for the auxiliary reservoir, so the second inequality holds. The auxiliary and target columns are disjoint and the anchor
 column has zero residual; consequently
 \[
 \|E_t^{\rm sc}\|_{\mathrm F}
 =\sqrt{(\mathcal R_t)^2+(\mathcal T_t)^2}.
 \]
 The reservoir-growth estimate gives
 $\mathcal R_t<\sqrt\gamma\,\mathcal R_{t-1}$, and hence, for $t\ge1$,
\begin{equation}
 \|E_t^{\rm sc}\|_{\mathrm F}
 \le\mathcal R_t+\mathcal T_t
 <\frac{\gamma+\sqrt\gamma}{2}\mathcal R_{t-1}
 <\gamma\|E_{t-1}^{\rm sc}\|_{\mathrm F}.
 \label{eq:feedback-complete-growth}
\end{equation}
 Initialize $\ell_0=1$, so
 $\widehat E_0=E_0^{\rm sc}$.  If
 $\ell_{t-1}=1$, then
 $\widehat E_{t-1}=E_{t-1}^{\rm sc}$ and the actual
 limiter ratio satisfies
 \[
 {\|E_t^{\rm sc}\|_{\mathrm F}\over
   \|\widehat E_{t-1}\|_{\mathrm F}+\varepsilon}
 \le {\|E_t^{\rm sc}\|_{\mathrm F}\over
   \|E_{t-1}^{\rm sc}\|_{\mathrm F}}<\gamma.
 \]
 Thus $\ell_t=1$; induction proves inactivity on every path.
\end{proof}

\paragraph{Proof of exact Embedding}
\label{app:active-limiter-embedding}

\begin{proposition}[Exact embedding]
\label{prop:embedding}
\label{prop:closed-target-reduction}
For every fixed threshold $\gamma>1$, the finite oracle in
\cref{eq:complete-embedded-oracle}, with rank one and canonical orientation,
has an inactive norm-growth limiter and exactly the scalar recurrence
\cref{eq:real-loop-inputs,eq:closed-counterexample-state,eq:real-loop-scales,eq:true-feedback-score}.
\end{proposition}

\begin{proof}
By \cref{lem:active-fixed-subspace,prop:limiter-reservoir}, $P_t=e_2$ and
the limiter factor is one on every sample path. The target-pair symmetry gives
task inner products $2n_t$ and $2y_t\kappa_t$ for each of the
two identical projected and residual pairs. All auxiliary columns of $C$
vanish. Hence, for
$D_t=P_tN_t+\widehat E_t$,
\begin{equation}
 \langle C,D_t\rangle=A_t,\qquad
 \langle\nabla f(W_t),D_t\rangle=h(z_t)A_t.
\label{eq:feedback-exact-alignment}
\end{equation}
Taking the inner product of the update with $C$ proves exact closure.
\end{proof}

\begin{proof}[Proof of \cref{rem:true-feedback-limiter}]
Fix $\gamma>1$ and use the finite active-limiter construction in
\cref{app:oracle-of-second-counterexample}. Proposition~\ref{prop:embedding} gives the
same scalar input, moment, direction, and scale processes as in the theorem,
while \cref{prop:limiter-reservoir} gives the unmodified residual update.
The negative-drift lemmas and the quantile $M_p$ depend only on this scalar
process, so \cref{lem:feedback-excursion-quantile} and the pre-exit coupling
in the proof of \cref{thm:true-feedback-nonconvergence} apply unchanged.
On $\{\mathcal M\le M_p\}$ and for
$z_0\ge1+\eta(M_p+1)$, the bound
\cref{eq:feedback-first-exit-bound} rules out a finite exit and yields
$z_t>1+\tfrac12\eta t$ for every $t$. Therefore the same divergence
and constant squared-gradient conclusion as in
\cref{eq:feedback-main-conclusion} holds with probability at least $p$.
\end{proof}

\raggedbottom

\section{Experimental Details for the Constructed Oracles}
\label{app:numerical-experiments}

This subsection gives details for the illustration \cref{fig:loss-for-constructed-examples}.

\subsection{Counterexample for Fira}
\label{app:lower-clip-zero-scale}

We use the construction in
\cref{eq:standard-fira-objective,eq:standard-fira-oracle} with
\(n=10\), rank \(r=1\), \(L=1\), \(\lambda_0=0.5\), and
\(\sigma=\sqrt{45}\), which gives \(\widetilde\sigma=1\).
All arms use \(\eta=0.05\) and run \(5{,}000\) iterations. We compare Fira and its prescaling, EMA, and prescaling-plus-EMA variants
without lower clipping, against PreFira with lower clipping \(\alpha=0.1\). All historical states start at zero.

\subsection{Second counterexample}
\label{app:adverse-alignment-experimental-setup}
We use the oracle recursion in
Appendix~\ref{app:true-feedback-proof}, with $\Lambda=50$.
We set $W_0=10C/8$, so $z_0=\langle C,W_0\rangle=10$, $f(W_0)=10$,
rank $r=1$, and zero initial first and second moments.
The rank-one basis is $P_t=e_2$.
The common optimizer parameters are
$\beta_1=0.9$, $\beta_2=0.999$, $\varepsilon=10^{-3}$,
$\eta=10^{-3}$.
PreFira uses $\alpha=0.1$. The EMA decay in Fira+prescaling and PreFira is $\rho=0.9$.
The figure reports mean losses over $64$ paired random seeds
for the first $3{,}000$ updates, recorded every $250$ updates. The lower clipping never activate in this oracle, so the trajectories of Fira + prescaling and PreFira overlap.

\section{Details of Pretraining and Finetuning Experiments}
\label{app:task-experiments}

\subsection{LLaMA Pretraining Details}
\label{app:pretraining-details}

We use C4 English, sequence
length 256, global batch 512, 10,000 updates for 60M model and 20,000 updates for 130M model, 10\% warmup updates, and cosine learning-rate decay
from $0.01$ to $0.001$, and projection refresh gap $\tau$ 200. The pretraining scaling parameter is $\alpha_G=0.25$. The norm growth limiter $\gamma$ is $1.01$, Adam $(\beta_1,\beta_2)=(0.9,0.999)$, and AdamW weight decay is $0$. The full-rank and GaLore results reported in the main text are taken from the original Fira paper \citep{chen2025fira}. For SubTrack++, we tune the learning rate in $\{5\times 10^{-4}, 1\times10^{-3}, 5\times10^{-3}\}$ for all pre-training experiments.

\subsection{Historical-decay and Refresh-step Transport Ablations}
\label{app:ablation-details}

We first vary the historical EMA decay $\rho$ while keeping other configurations fixed.
\begin{table}[H]
\caption{\textbf{Historical-decay ablation on LLaMA-60M at rank 128.}
Final validation PPL; lower is better.}
\label{tab:pretraining-rho-ablation}
\centering
\begin{tabular}{@{}lcccc@{}}
\toprule
Historical decay $\rho$ & $0$ & $0.8$ & $0.9$ & $0.95$ \\
\midrule
PPL & 31.286 & \textbf{31.269} & 31.293 & 31.326 \\
\bottomrule
\end{tabular}
\end{table}

At a projection refresh, PreFira transports the low-rank
first moment from the previous basis into the new basis. We investigate its effect by removing this component.
\begin{table}[H]
\caption{\textbf{Across-step first-moment transport ablation on LLaMA-60M at
rank 128.} Both variants use $\rho=0.8$; final validation PPL is reported.}
\label{tab:pretraining-transport-ablation}
\centering
\begin{tabular}{@{}lc@{}}
\toprule
Refresh method & PPL\\
\midrule
Transport between consecutive bases & \textbf{31.269}\\
Retain coordinates without transport & 31.289\\
\bottomrule
\end{tabular}
\end{table}

\subsection{RoBERTa-base fine-tuning details}
\label{app:roberta-finetuning-details}

The results for AdamW, GaLore and GoLore are taken from \citep{he2025subspace}. For each other algorithm, we tune the learning rate from
\(\{1\times10^{-5}, 2\times10^{-5}, 3\times10^{-5}, 4\times10^{-5}\}\). Each task runs 30 epochs.
The maximum sequence length is 512 tokens, and the learning rate decays linearly to zero.
We set the projected rank to \(r=4\) and the projected direction factor to \(\alpha_G=4\), with a default subspace refresh interval of \(\tau=500\) updates.
The default Adam parameters are \((\beta_1,\beta_2)=(0.9,0.999)\).
For SubTrack++, Fira, and PreFira, we set the norm growth limiter to \(\gamma=1.01\).
PreFira uses \(\rho=0.8\). SubTrack++ step size is set to \(3.0\). LDAdam uses \(\rho=0.908\) and Adam parameters \((\beta_1,\beta_2)=(0.908,0.99)\).

\subsection{Memory Profiling Results}

We compare peak GPU memory usage across optimizers when fine-tuning LLaMA2-7B on WinoGrande using NVIDIA A100 80GB GPUs. Specifically, we use a batch size of 1, a projection rank of $r=1024$, a subspace refresh interval of $\tau=500$ steps, and a maximum sequence length of 2048 tokens. All methods use BF16 precision, activation checkpointing, and PyTorch's fused scaled dot-product attention (SDPA). We compute gradients layer by layer for all methods. For LDAdam, the error-feedback buffer shares the memory allocated for gradients.

For each method, we measure peak memory usage during the first two optimization steps. For methods with periodic subspace refreshes, we additionally profile the refresh phases. In each such phase, we perform one warm-up step and then advance the optimizer's step counters to the target refresh step, skipping the intervening training steps. We report the peak allocated memory per GPU across all measured steps, including initialization and, where applicable, subspace refreshes.

\begin{table}[H]
    \caption{\textbf{Peak allocated GPU memory for LLaMA2-7B fine-tuning on WinoGrande with activation checkpointing and fused SDPA.}}
    \label{tab:llama2-7b-memory-ac}
    \centering
    \resizebox{\linewidth}{!}{%
        \begin{tabular}{@{}lccccccc@{}}
            \toprule
            Method & AdamW & LDAdam & GaLore & GoLore & SubTrack++ & Fira & PreFira \\
            \midrule
            Peak memory (GiB) & 39.25 & 35.06 & 23.57 & 23.56 & 26.50 & 23.57 & 23.57 \\
            \bottomrule
        \end{tabular}%
    }
\end{table}




\end{document}